\documentclass[10pt,twocolumn,letterpaper]{article}

\usepackage[pagenumbers]{cvpr} 

\usepackage{microtype}
\usepackage{multirow}
\usepackage[table]{xcolor}

\definecolor{cvprblue}{rgb}{0.21,0.49,0.74}
\usepackage[breaklinks,colorlinks,allcolors=cvprblue]{hyperref}

\title{\vspace{-14pt}CAMEL: Capability-Aware Motif Self-Evolution for Video LLMs}

\author{%
Yuchen Sun$^{1,2,*}$ \quad
Siyuan Cheng$^{2,*}$ \quad
Shi-Zhe Chen$^{2,\dagger,\ddagger}$ \quad
Yixin Qin$^{2}$ \quad
Yifan Wang$^{2}$ \\[1pt]
Jinwen Luo$^{2}$ \quad
Bozhong Tian$^{2}$ \quad
Zheng Wei$^{2,\dagger}$ \quad
Wei Xi$^{1,\dagger}$ \\[4pt]
{\normalsize $^{1}$Xi'an Jiaotong University \quad $^{2}$Tencent} \\[2pt]
{\small $^{*}$Equal contribution \qquad $^{\dagger}$Corresponding author \qquad $^{\ddagger}$Project lead} \\[2pt]
{\normalsize Project Page: \url{https://harry0021.github.io/CAMEL/}}\vspace{-12pt}
}

\providecommand{\our}{CAMEL}

\begin{document}
\maketitle
\begin{abstract}
    Recursive self-improvement (RSI) offers a promising paradigm for advancing video large language models (Video LLMs) through iterative task generation and self-training. 
    However, self-generated supervision and sample-level feedback provide limited insight into the spatio-temporal reasoning structures underlying capability deficits, risking the reinforcement of familiar reasoning patterns rather than the development of underrepresented capabilities. 
    To address this, we propose \our, a capability-aware motif self-evolution framework that unifies task construction and capability diagnosis through shared spatio-temporal graph motifs. 
    \our\ constructs a hierarchical spatio-temporal knowledge graph and employs typed motifs to guide multi-hop task construction and fine-grained capability assessment. 
    Motif-wise diagnosis directs supervision toward underdeveloped reasoning structures, while zero-frame blind probing filters language-prior shortcuts. 
    Experiments across up to five recursive rounds, three model scales, and five long-video benchmarks show that \our\ improves overall full-benchmark and shortcut-filtered Video-Oasis averages over the base models and prior self-evolution baselines. 
    Under a matched 32-frame input budget on Qwen3-VL-8B, \our\ outperforms Video-Zero and VisPlay across all five rounds, reaching peak gains of $+0.57\text{pp}$ on the full-benchmark average and $+1.30\text{pp}$ on the Video-Oasis average over the base model.
    
    \end{abstract}
\section{Introduction}
\label{sec:intro}

Recursive self-improvement (RSI) enables large language models (LLMs) to autonomously synthesize supervision and iteratively refine their capabilities from feedback, reducing reliance on static human-annotated corpora~\cite{zhao2025absolutezero,huang2026rzero,he2025visplay,wang2026vzero}.
\begin{figure}[t]
  \centering
   \includegraphics[width=0.95\linewidth]{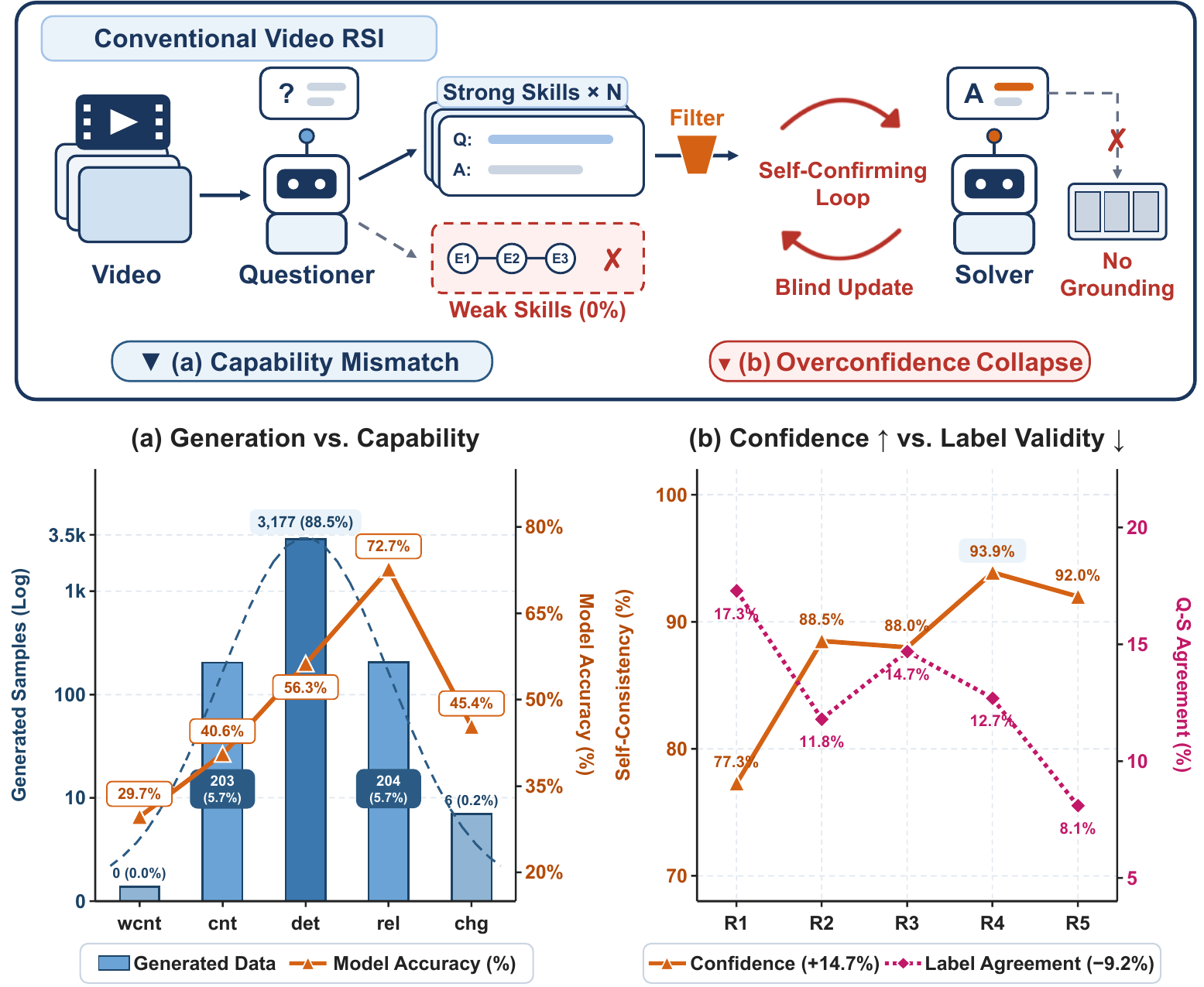}

   \caption{\textbf{Pitfalls of conventional video RSI.} (\textbf{Top}): Unconstrained Questioner--Solver co-evolution falls into a self-confirming loop. (\textbf{a}) Across five representative sub-skills selected from our 11-skill video reasoning taxonomy (details in Appendix), generated data concentrates on single-event perception (\texttt{det}, \texttt{rel}, \texttt{cnt}) while leaving cross-event transitions (\texttt{chg}, a major benchmark demand) and wide-margin counting (\texttt{wcnt}) nearly absent; (\textbf{b}) Solver self-consistency rises while Questioner--Solver pseudo-label agreement collapses across rounds.}
   \label{fig:intro}
\end{figure}
This paradigm is particularly promising for Video LLMs, as long videos offer rich unlabeled spatio-temporal streams to progressively cultivate complex video reasoning.
Among parametric model self-evolution approaches, Questioner--Solver co-evolution is a prevalent paradigm, where a questioner generates training tasks, a solver learns from them, and solving feedback guides subsequent iterations~\cite{zhang2026videozero,huang2026evovid}. 
However, because the model's priors govern both task generation and feedback evaluation, this closed loop risks becoming self-reinforcing: the model tends to generate tasks aligned with its familiar reasoning patterns, mistaking high agreement on such self-confirming tasks for capability growth rather than expanding underrepresented reasoning structures. 
To diagnose this issue, we subdivide the capabilities required by current video benchmarks into 11 fine-grained reasoning sub-skills (detailed in the Appendix) and inspect five representative ones on VisPlay~\cite{he2025visplay} in \cref{fig:intro}: wide-margin counting (\texttt{wcnt}), fine-grained counting (\texttt{cnt}), single-event attribute perception (\texttt{det}), intra-scene entity interaction (\texttt{rel}), and cross-event state transition (\texttt{chg}). 
Empirical diagnosis reveals a clear structural skew: generated supervision concentrates heavily on single-event perception (\texttt{det} at $88.5\%$) while producing almost no tasks for cross-event state transitions (\texttt{chg} at $0.2\%$, vs.\ $17.1\%$--$26.2\%$ in downstream benchmarks) or wide-margin counting (\texttt{wcnt} at $0.0\%$; \cref{fig:intro}a), and solver self-consistency ($s \ge 0.3$ across $9$ rollouts) rises ($77.3\%\rightarrow 92.0\%$) even as Questioner--Solver pseudo-label agreement collapses ($17.3\%\rightarrow 8.1\%$) across iterations (\cref{fig:intro}b; full R1--R5 diagnosis in Appendix). 
Recent efforts constrain this loop through graph-guided task construction~\cite{qiu2025step} or capability-adaptive curricula~\cite{zeng2026curevo}. 
However, the relational structures embodied in generated tasks remain decoupled from the model's evolving capability states: task-level or coarse capability scores can signal that the model is weak, but not which spatio-temporal reasoning structures are underdeveloped.
Without this correspondence, self-generated supervision continues to follow the model's existing preferences rather than its actual deficits, leaving the closed loop vulnerable to reinforcing its inherent biases.

To overcome this, we propose \textbf{C}apability-\textbf{A}ware \textbf{M}otif Self-\textbf{E}vo\textbf{l}ution (\textbf{\our}), a video self-evolution framework that \textbf{represents task structures and model capabilities using shared spatio-temporal graph motifs}. 
As a result, the model gains structured supervision tailored to its current capability state, enabling deficit-oriented recursive self-improvement.
Each motif specifies the spatio-temporal relational composition a task requires while also serving as a unit of capability measurement, mapping diagnosed deficits directly onto the relational structures to reinforce. 
In each round, \our\ prioritizes graph-derived tasks that target weak structures based on the model's current capability profile; these capability shifts subsequently reshape the supervision distribution for the next round, establishing a closed-loop co-evolution of \emph{capability and supervision}.
Specifically, \our\ constructs a hierarchical spatio-temporal knowledge graph (ST-KG) via coarse-to-fine observation to derive motif-based supervision, utilizing zero-frame blind probing to filter out language-prior shortcuts. Family-wise evaluation on a fixed, self-generated diagnostic set from training-disjoint videos directs task selection toward underdeveloped reasoning structures. Finally, Group Relative Policy Optimization (GRPO)~\cite{shao2024deepseekmath} updates the model on these selected tasks, where subsequent supervision regeneration and capability reassessment close the recursive loop independently of downstream benchmark feedback.

We evaluate \our\ over up to five rounds, three model scales, and five long-video understanding and reasoning benchmarks—VideoMME-Long, Video-Holmes, LongVideoBench, LVBench, and MLVU~\cite{fu2025videomme,wu2024longvideobench,zhou2024mlvu,videoholmes,lvbench}—alongside the four available Video-Oasis shortcut-filtered subsets~\cite{videooasis}, analyzing both its round-wise progression and component-level mechanisms.
Our main contributions are threefold:
\begin{itemize}
\item \textbf{A Graph-Defined Capability Space.} 
We formulate video self-improvement over a three-tier space of spatio-temporal motif families, making task construction, capability measurement, and training priorities refer to the same explicit reasoning structures.

\item \textbf{Capability-Conditioned Recursive Task Acquisition.} 
We develop a closed loop that couples motif-based supervision and graph-referenced verification with self-diagnosis and policy updates, using measured deficits to adapt task selection across rounds.

\item \textbf{Multi-Scale, Multi-Round Empirical Evaluation.} 
We evaluate \our\ across three model scales, up to five recursive rounds, and five full benchmarks and four Video-Oasis shortcut-filtered subsets, accompanied by fine-grained ablation and diagnostic analyses of each framework component.
\end{itemize}

\section{Related Work}
\label{sec:related_work}

\subsection{Video Large Language Models}
Recent video large language models (Video LLMs) have advanced spatio-temporal perception and long-context reasoning through stronger visual-temporal encoders and long-horizon instruction tuning~\cite{zhang2025videollama,wang2025internvideo2,qwen3vl}, agentic frame retrieval and tool use~\cite{wang2024videoagent,ma2024drvideo,lin2026videoseek}, and reinforcement post-training~\cite{feng2025videor1,wang2025timer1}.
Concurrently, structured video representations—such as hierarchical event trees, causal timelines, and spatio-temporal scene graphs—have been explored to explicitly capture cross-segment entity and event relations for compositional video reasoning~\cite{guo2024trace,wang2024videotree,meng2025openo3video,qiu2025step}. 
However, most training pipelines still depend on costly human annotations or static one-round supervision.

\subsection{Recursive Self-Improvement}
From the perspective of \emph{what evolves}~\cite{tao2024selfevolution,gao2026selfevolving}, recursive self-improvement (RSI) methods can be grouped into three paradigms:

\paragraph{Artifact Iterative Optimization.}
Keeping both the model and its pipeline fixed, this paradigm iteratively refines task outputs—such as text, code, or scientific algorithms—against an evaluator~\cite{madaan2023selfrefine,novikov2025alphaevolve}, optimizing target artifacts rather than the underlying model.

\paragraph{Agent Harness Self-Improvement.}
This paradigm freezes model weights and evolves external non-parametric harnesses such as prompts, workflows, memory, or tool-use programs~\cite{zelikman2023stop,zhang2024aflow,lee2026metaharness,zhang2026selfharness}, including video agent systems that iteratively revise observation and retrieval pipelines around frozen VLMs~\cite{xu2026videoharness,luo2026videorsi,lin2026videoharnesssrsi,cui2026metavideoagent}.
Their improvements reside in external inference-time components rather than in the model parameters themselves.

\paragraph{Parametric Model Self-Evolution.}
The third paradigm, which \our\ follows, evolves the model itself through parameter updates guided by self-play, verifiable rewards, or internally generated feedback~\cite{zelikman2022star,huang2022large,yuan2024selfrewarding,chen2024spin}.
In unimodal LLMs, recent methods synthesize training problems through proposer--solver co-evolution, zero-sum games, or executable environments~\cite{dong2025stp,zhao2025absolutezero,zhou2025self,liu2025spiral,huang2026rzero}.
Subsequent works extend this loop to static-image VLMs using gamified self-play, coarse-to-fine perception bootstrapping, or answer-consensus filtering~\cite{wang2026visionzero,zhang2025viper,he2025visplay,wang2026vzero}, and further to Video LLMs via localized evidence discovery or temporal-perturbation rewards~\cite{jung2026evoground,zhang2026videozero,huang2026evovid}.
To go beyond unconstrained task generation and uniform sampling, graph-guided self-training synthesizes multi-step video QA from spatio-temporal scene graphs~\cite{qiu2025step}. 
In contrast, diagnostic and curriculum-guided methods reallocate training quotas using difficulty schedules or coarse capability feedback~\cite{liang2025sws,fan2026darc,zeng2026curevo}.


\section{Method}

\begin{figure*}[!t]
\centering
\includegraphics[width=0.95\textwidth]{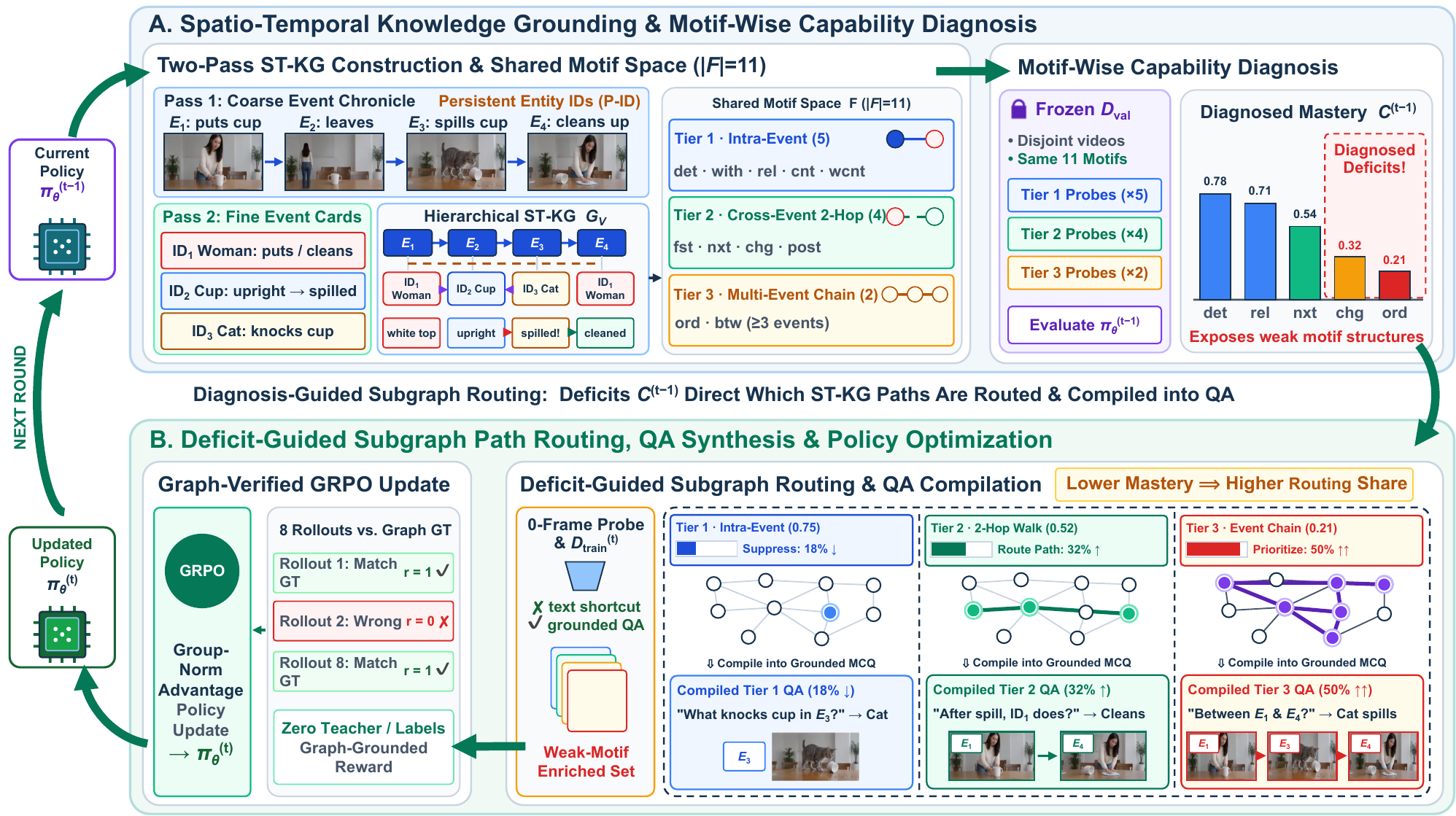}
\caption{\textbf{Overview of \our.} \textbf{(A) Knowledge grounding and capability diagnosis.} Two-pass observation builds hierarchical spatio-temporal knowledge graphs (ST-KGs) from unlabeled videos and defines a shared three-tier motif space. A frozen probe set from video-disjoint data assesses motif-wise mastery and identifies weaknesses. \textbf{(B) Deficit-guided synthesis and policy optimization.} Diagnosed weaknesses guide adaptive subgraph retrieval and grounded MCQ generation, while a zero-frame probe filters text-solvable samples. Graph-verified rewards drive GRPO updates, producing the next-round policy without external teachers or human annotations.}
\label{fig:main}
\end{figure*}

We propose \our, a closed-loop video self-evolution framework that recursively improves a single Vision-Language Model (VLM) policy $\pi_{\theta}$ over rounds $t=1,\ldots,T$ (initialized from $\pi_{\theta}^{(0)}$) using only raw, unlabeled videos.
To overcome the structural decoupling between task generation and capability evaluation in conventional self-evolution, \our\ represents both task structures and model capabilities with a shared set of spatio-temporal graph motif families $\mathcal{F}$ (\cref{fig:main}). 
Over hierarchical ST-KGs constructed from unlabeled videos, each motif family $f \in \mathcal{F}$ serves simultaneously as a structural template for task synthesis and a coordinate for capability evaluation—instantiating both a frozen, video-disjoint diagnostic probe set $\mathcal{D}_{\mathrm{val}}$ and dynamic training tasks from the same motif grammar. Because diagnostic probes in $\mathcal{D}_{\mathrm{val}}$ and candidate motifs in the round-$t$ training graphs $\{\mathcal{G}_V^{(t)}\}$ (constructed by the pre-update policy $\pi_{\theta}^{(t-1)}$ over training videos $V$) are indexed by the identical coordinates $\mathcal{F}$, evaluating $\pi_{\theta}^{(t-1)}$ on $\mathcal{D}_{\mathrm{val}}$ via the diagnostic operator $\mathcal{E}$ yields a family-wise capability profile $C^{(t-1)}$, which directly guides the task acquisition operator $\mathcal{A}$ under budget $M$ to synthesize the training set $\mathcal{D}_{\mathrm{train}}^{(t)}$ for the policy optimization operator $\mathcal{U}$:
\begin{equation}
    \pi_{\theta}^{(t)} = \mathcal{U}\!\Big(
        \pi_{\theta}^{(t-1)},\;
        \mathcal{A}\!\big(\{\mathcal{G}_V^{(t)}\},\, \underbrace{\mathcal{E}(\pi_{\theta}^{(t-1)},\, \mathcal{D}_{\mathrm{val}})}_{C^{(t-1)}},\, M\big)
    \Big).
\label{eq:COMET_closed_loop}
\end{equation}
Through this recursive co-evolution $(\pi_{\theta}^{(t-1)}, C^{(t-1)}) \rightarrow (\pi_{\theta}^{(t)}, C^{(t)})$ over $\mathcal{F}$, capability evaluation and task synthesis operate as a unified closed loop in which diagnosed structural deficits continuously reshape the next round's supervision (\cref{sec:method_kg,sec:method_diagnosis,sec:method_synthesis,sec:method_grpo}).

\subsection{Graph-Defined Capability Space}
\label{sec:method_kg}

Directly prompting a VLM to invent complex video questions from sampled frames conflates visual perception with relational composition, obscuring which reasoning skill a task actually targets and inducing cross-clip hallucinations. \our\ decouples visual observation from task formulation by mapping each video $V$ into a two-layer ST-KG $\mathcal{G}_V$ (omitting round index $t$ for brevity), whose subgraph topologies define our shared capability space $\mathcal{F}$.

\paragraph{Coarse-to-Fine ST-KG Construction.}
To capture both global narrative structure and localized visual details within context limits, $\pi_{\theta}^{(t-1)}$ constructs $\mathcal{G}_V$ via a two-pass observation protocol:
\begin{itemize}
    \item \textbf{Pass 1: Coarse Whole-Video Chronicle.} We uniformly sample the full video at intervals no denser than two seconds (at most $128$ timestamped frames). From this global view, $\pi_{\theta}^{(t-1)}$ partitions the video into at most $16$ chronological, non-overlapping coarse events, recording each event's frame-snapped temporal interval, concise action--scene summary, salient entity roles, and observation confidence. Recurring entities across events are canonicalized and bound to persistent global entity IDs.
    \item \textbf{Pass 2: Fine-Grained Event Observation.} For each retained event, we lock its temporal window and densely sample up to $12$ high-resolution frames. Conditioned on the event's entity inventory and persistent global IDs, $\pi_{\theta}^{(t-1)}$ performs close-up inspection to produce a fine observation card containing refined entity mentions, intra-event subject--predicate--object interactions, and checkable atomic visual facts.
\end{itemize}
We fuse both passes into $\mathcal{G}_V$, where nodes represent events, entities, and atomic visual facts, connected by four core relational edges: \emph{temporal precedence}, \emph{cross-event identity persistence}, \emph{intra-scene co-occurrence}, and \emph{directed semantic interaction}.

\paragraph{Three-Tier Single-Hop and Multi-Hop Motif Space ($\mathcal{F}$).}
Over $\mathcal{G}_V$, we instantiate $|\mathcal{F}|=11$ subgraph motif families as persistent structural coordinates across videos and rounds, organized by relational hop complexity into three progressive tiers (formal definitions and templates for all $11$ families are in the Appendix):
\begin{itemize}
    \item \textbf{Tier 1: Single-Hop Intra-Event Motifs (5 families).} Confined within a single event and its fine observation card, these local subgraphs measure visual grounding and intra-scene perception—covering appearance-disambiguated attribute/action perception (\texttt{det}), entity co-occurrence (\texttt{with}), directed subject--predicate--object interaction (\texttt{rel}), fine-grained instance counting (\texttt{cnt}), and wide-margin counting (\texttt{wcnt}).
    \item \textbf{Tier 2: Two-Hop Cross-Event Motifs (4 families).} Traversing temporal precedence or identity persistence edges across two non-overlapping events, these walks query entity debut ordering (\texttt{fst}), cross-event action progression (\texttt{nxt}), post-action state/attribute transitions (\texttt{chg}), and cross-time object interactions (\texttt{post}).
    \item \textbf{Tier 3: Multi-Hop Chronological Chain Motifs (2 families).} Spanning scene-coherent paths of three or more sequential events, these global temporal subgraphs query multi-event permutation ordering (\texttt{ord}) and intermediate event interpolation (\texttt{btw}).
\end{itemize}

\subsection{Structural Capability Diagnosis}
\label{sec:method_diagnosis}

To prevent the policy from reinforcing language-prior shortcuts or already-mastered perception skills, \our\ performs self-diagnosis at both the instance level and the motif-family level without accessing downstream benchmarks:

\paragraph{Instance-Level Visual Grounding Diagnosis via Zero-Frame Blind Probing.}
To diagnose whether a candidate MCQ $(V, q, a^*)$ genuinely requires visual evidence from the motif's temporal span rather than text-only priors, we subject each compiled candidate to a Zero-Frame Blind Probe. We feed only the text prompt $q$ (with $0$ frames) to $\pi_{\theta}^{(t-1)}$ under a forced-guess instruction across $3$ rollouts. Any candidate answered correctly in a majority of blind trials ($\ge 2/3$) is diagnosed as a text-solvable shortcut and discarded.

\paragraph{Family-Level Deficit Diagnosis on Frozen $\mathcal{D}_{\mathrm{val}}$.}
Before round $t=1$, we apply the initial policy $\pi_{\theta}^{(0)}$ and the motif compilation and blind-probing pipeline to held-out raw videos strictly disjoint from the training pool to construct the diagnostic probe set $\mathcal{D}_{\mathrm{val}}$, which rebalances answer options within each family and remains frozen across all rounds as a stationary coordinate reference. Prior to task acquisition in round $t$, we evaluate $\pi_{\theta}^{(t-1)}$ on $\mathcal{D}_{\mathrm{val}}$ and record its empirical accuracy $c_f^{(t-1)} \in [0, 1]$ on each family $f \in \mathcal{F}$, assembling the capability profile $C^{(t-1)} = \{c_f^{(t-1)}\}_{f \in \mathcal{F}}$. Because $\mathcal{D}_{\mathrm{val}}$ shares the exact topological coordinates $\mathcal{F}$ as the training graphs on disjoint videos, the deficit $1 - c_f^{(t-1)}$ directly pinpoints which single-hop or multi-hop reasoning structures remain underdeveloped. To verify that this self-generated diagnostic signal is reliable, a post-hoc dense-frame audit supports 223/224 probe labels and all 224 motif assignments; full details are provided in the Appendix.

\subsection{Deficit-Guided Task Acquisition and Synthesis}
\label{sec:method_synthesis}
\label{sec:method_acquisition}

Uniformly sampling graph paths naturally floods the training pool with abundant single-hop perception items while starving complex temporal compositions. Instead, \our\ uses the diagnosed capability profile $C^{(t-1)}$ and blind probing to actively steer task acquisition via adaptive subgraph routing and MCQ compilation in round $t$.

\paragraph{Adaptive Subgraph Routing.}
To concentrate the round budget $M$ on underdeveloped reasoning structures, each motif family $f \in \mathcal{F}$ receives a routing priority weight $w_f^{(t)} = \max(0.05,\, 1 - c_f^{(t-1)})$ proportional to its diagnosed deficit $1 - c_f^{(t-1)}$ (with a $0.05$ floor to preserve support for mastered skills), determining its target motif quota $Q_f^{(t)}$:
\begin{equation}
    Q_f^{(t)} = M \cdot \frac{w_f^{(t)}}{\sum_{k \in \mathcal{F}} w_k^{(t)}}.
\label{eq:quota_allocation}
\end{equation}
(For scarce families with fewer than $10$ probes on $\mathcal{D}_{\mathrm{val}}$, per-video subgraph extraction is left unthrottled so candidate supply is not bottlenecked by small-sample variance; see Appendix.)
As the policy masters Tier-1 single-hop motifs ($c_f^{(t-1)} \uparrow$), their routing weight $w_f^{(t)}$ and quota $Q_f^{(t)}$ automatically contract, redirecting subgraph extraction toward unmastered Tier-2 and Tier-3 multi-hop temporal structures.

\paragraph{Grounded MCQ Compilation.}
Guided by the target quotas $Q_f^{(t)}$ and inspired by structured subgraph sampling~\cite{websailor}, \our\ routes subgraph queries across the round-$t$ training graphs $\{\mathcal{G}_V^{(t)}\}$ (enforcing a per-video cap per family so no single clip dominates) and projects each matched motif into a four-way MCQ tuple $(V, q, a^*)$ with ground-truth option $a^* \in \{\text{A, B, C, D}\}$ and three hard distractors mined from competing nodes of the same semantic type within $\mathcal{G}_V^{(t)}$. Retaining only candidates verified by the zero-frame blind probe (\cref{sec:method_diagnosis}), we fulfill the target quotas $Q_f^{(t)}$ (if a scarce family yields fewer than $Q_f^{(t)}$ valid tasks, all are retained and the residual budget is redistributed proportionally), with answer option positions balanced and shuffled to form $\mathcal{D}_{\mathrm{train}}^{(t)}$.

\subsection{Recursive Policy Optimization}
\label{sec:method_grpo}

We initialize $\pi_{\theta}^{(t)}$ from $\pi_{\theta}^{(t-1)}$ and optimize it on the deficit-guided training set $\mathcal{D}_{\mathrm{train}}^{(t)}$ via GRPO~\cite{shao2024deepseekmath}. Because each task $(V, q, a^*) \in \mathcal{D}_{\mathrm{train}}^{(t)}$ is compiled from an explicit graph motif and filtered against text-only shortcuts, its reference option $a^*$ provides verifiable supervision without external teachers or process verifiers.
For each task, rollouts sampled from $\pi_{\theta}^{(t-1)}$ receive a binary reward of $1$ if and only if the extracted option letter matches $a^*$ in the required format (and $0$ otherwise), and $\pi_{\theta}^{(t)}$ is updated via group-normalized advantages. The improved policy $\pi_{\theta}^{(t)}$ then closes the loop for round $t+1$ by regenerating refined ST-KGs $\{\mathcal{G}_V^{(t+1)}\}$ and updating $C^{(t)}$ on $\mathcal{D}_{\mathrm{val}}$.

\providecommand{\up}[1]{\textcolor{teal!80!black}{\scriptsize\,(+#1)}}
\providecommand{\down}[1]{\textcolor{gray}{\scriptsize\,(#1)}}
\providecommand{\flatdelta}[1]{\textcolor{gray}{\scriptsize\,(#1)}}

\section{Experiments}
\label{sec:experiments}

We conduct extensive experiments across multiple model scales and architectures over multiple self-evolution rounds to evaluate \our's effectiveness, out-of-distribution generalization, resistance to linguistic shortcuts, and component-level contributions.

\subsection{Experimental Setup}
\label{sec:exp_setup}

\paragraph{Training Video Sources.}
All training questions are generated from raw videos, with accompanying annotations discarded. For \texttt{Qwen3.5-9B/27B}, the training pool contains 600 LLaVA-Video-178K~\cite{llavavideo} and CG-Bench clips~\cite{cgbench}, each at least 90 seconds long. For \texttt{Qwen3-VL-8B-Instruct}, we use 600 raw Open-o3-Video clips~\cite{meng2025openo3video} to align the video source and training scale with Video-Zero~\cite{zhang2026videozero}. For each backbone, the frozen diagnostic set $\mathcal{D}_{\mathrm{val}}$ (\cref{sec:method_diagnosis}) is constructed from held-out videos strictly disjoint from the 600 training clips (details in the Appendix).


\begin{table*}[t]
    \centering
    \caption{
    \textbf{Full and Video-Oasis evaluation on \texttt{Qwen3-VL-8B-Instruct}.}
    \textbf{F}: full benchmark; \textbf{O}: Video-Oasis~\cite{videooasis} subset.
    Parentheses show change vs.\ the 32-frame base; \textbf{bold} is best among 32-frame methods.
    All baselines are reproduced on the same 600 Open-o3-Video clips; Video-RSI~\cite{luo2026videorsi} and VHRSI~\cite{xu2026videoharness} use their published frame budgets as system references.
    }
    \label{tab:qwen3vl_full_oasis}
  
    \setlength{\tabcolsep}{3.0pt}
    \renewcommand{\arraystretch}{1.04}
    \resizebox{\textwidth}{!}{%
    \begin{tabular}{ll*{4}{cc}ccc}
        \toprule
        \multirow{2}{*}{\textbf{Method}}
        & \multirow{2}{*}{\textbf{Round}}
        & \multicolumn{2}{c}{\textbf{VideoMME-Long}}
        & \multicolumn{2}{c}{\textbf{Video-Holmes}}
        & \multicolumn{2}{c}{\textbf{LongVideoBench}}
        & \multicolumn{2}{c}{\textbf{LVBench}}
        & \multicolumn{1}{c}{\textbf{MLVU}}
        & \multicolumn{2}{c}{\textbf{Average}} \\
        \cmidrule(lr){3-4}
        \cmidrule(lr){5-6}
        \cmidrule(lr){7-8}
        \cmidrule(lr){9-10}
        \cmidrule(lr){11-11}
        \cmidrule(lr){12-13}
        & & \textbf{F} & \textbf{O}
          & \textbf{F} & \textbf{O}
          & \textbf{F} & \textbf{O}
          & \textbf{F} & \textbf{O}
          & \textbf{F}
          & \textbf{F} & \textbf{O} \\
        \midrule
  
        32-frame Base
        & Base
        & 55.70 & 27.63
        & 41.45 & 19.62
        & 59.80 & 32.35
        & 39.98 & 24.01
        & 64.14
        & 52.21 & 25.90 \\
        \midrule
  
        \rowcolor{gray!15}
        \multicolumn{13}{l}{\textit{Agent Harness Self-Improvement Baselines}} \\
        \midrule
  
        Video-RSI~\cite{luo2026videorsi}
        & Final
        & 42.11 & 19.39
        & 31.03 & 17.95
        & 47.34 & 24.68
        & 36.09 & 25.00
        & 55.89
        & 42.49 {\scriptsize $(-9.72)$} & 21.76 {\scriptsize $(-4.14)$} \\
  
        VHRSI~\cite{xu2026videoharness}
        & Final
        & 52.67 & 26.24
        & 41.97 & 23.90
        & 66.87 & 44.01
        & 47.45 & 33.24
        & 71.76
        & 56.14 {\scriptsize $(+3.93)$} & 31.85 {\scriptsize $(+5.95)$} \\
        \midrule
  
        \rowcolor{gray!15}
        \multicolumn{13}{l}{\textit{Parametric Model Self-Evolution Baselines}} \\
        \midrule
  
        \multirow{5}{*}{VisPlay~\cite{he2025visplay}}
        & R1
        & 55.56 & 27.76
        & 41.15 & 18.79
        & 60.58 & 31.86
        & 40.35 & 24.46
        & 64.26
        & 52.38 {\scriptsize $(+0.17)$} & 25.72 {\scriptsize $(-0.18)$} \\
  
        & R2
        & 55.67 & 27.00
        & 41.26 & 18.68
        & 59.69 & 31.12
        & 40.35 & 24.46
        & 64.54
        & 52.30 {\scriptsize $(+0.09)$} & 25.32 {\scriptsize $(-0.58)$} \\
  
        & R3
        & 55.78 & 28.14
        & 41.86 & 19.31
        & 59.99 & 31.31
        & 40.35 & 23.78
        & 64.44
        & 52.48 {\scriptsize $(+0.27)$} & 25.64 {\scriptsize $(-0.26)$} \\
  
        & R4
        & 55.67 & 27.00
        & 41.21 & 18.68
        & 60.51 & 31.86
        & 40.22 & 23.65
        & \textbf{64.90}
        & 52.50 {\scriptsize $(+0.29)$} & 25.30 {\scriptsize $(-0.60)$} \\
  
        & R5
        & 55.78 & 28.14
        & 41.10 & 18.79
        & 60.28 & 31.31
        & 40.41 & 23.65
        & 64.63
        & 52.44 {\scriptsize $(+0.23)$} & 25.47 {\scriptsize $(-0.43)$} \\
        \midrule
  
        \multirow{5}{*}{Video-Zero~\cite{zhang2026videozero}}
        & R1
        & 55.33 & 28.26
        & 41.88 & 19.31
        & 60.73 & 32.11
        & 39.88 & 24.64
        & 63.94
        & 52.35 {\scriptsize $(+0.14)$}
        & 26.08 {\scriptsize $(+0.18)$} \\
  
        & R2
        & 55.41 & 28.39
        & 41.79 & 19.52
        & 60.51 & 31.92
        & 39.47 & 23.96
        & 64.08
        & 52.25 {\scriptsize $(+0.04)$}
        & 25.95 {\scriptsize $(+0.05)$} \\
  
        & R3
        & 54.89 & 27.50
        & 41.26 & 19.03
        & 60.63 & 31.80
        & 39.62 & 23.65
        & 63.91
        & 52.06 {\scriptsize $(-0.15)$}
        & 25.50 {\scriptsize $(-0.40)$} \\
  
        & R4
        & 55.26 & 28.52
        & 41.52 & 19.55
        & 60.68 & 31.74
        & 39.42 & 23.33
        & 64.00
        & 52.18 {\scriptsize $(-0.03)$}
        & 25.79 {\scriptsize $(-0.11)$} \\
  
        & R5
        & 55.26 & 28.26
        & 41.14 & 19.00
        & 60.66 & 31.86
        & 39.23 & 23.74
        & 63.85
        & 52.03 {\scriptsize $(-0.18)$}
        & 25.72 {\scriptsize $(-0.18)$} \\
        \midrule
  
        \multirow{5}{*}{\textbf{\our\ (Ours)}}
        & R1
        & \textbf{56.07} & 28.14
        & \textbf{42.51} & 20.01
        & 60.63 & 32.41
        & 39.77 & 23.92
        & 63.77
        & 52.55 {\scriptsize $(+0.34)$}
        & 26.12 {\scriptsize $(+0.22)$} \\
  
        & R2
        & 55.74 & 28.64
        & 42.39 & 20.08
        & 60.56 & 31.61
        & 39.88 & 24.10
        & 63.81
        & 52.48 {\scriptsize $(+0.27)$}
        & 26.11 {\scriptsize $(+0.21)$} \\
  
        & R3
        & 55.56 & \textbf{29.53}
        & 42.48 & 20.49
        & 60.66 & 32.78
        & 40.24 & 25.05
        & 64.40
        & 52.67 {\scriptsize $(+0.46)$}
        & 26.96 {\scriptsize $(+1.06)$} \\
  
        & R4
        & 55.63 & 29.40
        & 42.44 & 20.60
        & \textbf{60.78} & \textbf{33.03}
        & \textbf{40.65} & 25.45
        & 64.41
        & \textbf{52.78} {\scriptsize $(+0.57)$}
        & 27.12 {\scriptsize $(+1.22)$} \\
  
        & R5
        & 55.48 & \textbf{29.53}
        & 42.35 & \textbf{20.84}
        & 60.50 & 32.90
        & 40.63 & \textbf{25.54}
        & 64.40
        & 52.67 {\scriptsize $(+0.46)$}
        & \textbf{27.20} {\scriptsize $(+1.30)$} \\
        \bottomrule
    \end{tabular}%
    }
  \end{table*}

\paragraph{Evaluation Benchmarks.}
We evaluate all models on five representative video understanding benchmarks spanning diverse durations and reasoning dimensions:
(1) Video-MME~\cite{fu2025videomme} (reporting the most challenging VideoMME-Long split),
(2) Video-Holmes~\cite{videoholmes} (multi-clue suspense and causal reasoning),
(3) LongVideoBench~\cite{wu2024longvideobench} (referring perception and cross-moment relation reasoning),
(4) LVBench~\cite{lvbench} (extreme long-video multi-skill composition), and
(5) MLVU~\cite{zhou2024mlvu} (single-detail, multi-detail, and holistic long-video understanding).
Across all backbones, alongside full-benchmark accuracy (F), we report accuracy on the \textbf{Video-Oasis} shortcut-filtered subsets (O)~\cite{videooasis} across VideoMME-Long, Video-Holmes, LongVideoBench, and LVBench (Video-Oasis does not define an MLVU subset; dataset statistics are in the Appendix). Because Video-Oasis audits and removes the $55\%$ of benchmark queries solvable without visual input or temporal context, its retained subsets provide a stringent test of genuine video-native reasoning.

\paragraph{Implementation and Evaluation Protocols.}
We evaluate \our\ on three open-source VLM backbones: \texttt{Qwen3-VL-8B-Instruct}~\cite{qwen3vl} over $T=5$ rounds (matching the 5-round protocol of Video-Zero~\cite{zhang2026videozero} and VisPlay~\cite{he2025visplay}), and \texttt{Qwen3.5-9B} and \texttt{Qwen3.5-27B}~\cite{qwen35} over $T=3$ rounds.
In each round, the policy is optimized via GRPO~\cite{shao2024deepseekmath} using $32$ uniformly sampled frames per video, with the next-round training mixture determined solely by self-diagnosis on $\mathcal{D}_{\mathrm{val}}$ without accessing any benchmark results.
During evaluation, videos are sampled at $2\,\text{fps}$ and uniformly subsampled to $32$ frames across the full video duration when exceeding $32$ frames, and all accuracies are computed over the strict full-benchmark and Video-Oasis denominators, scoring any unextracted or errored response as incorrect. Following the Video-Zero evaluation protocol on \texttt{Qwen3-VL-8B-Instruct}, Base, Video-Zero, and \our\ are evaluated using official sampling ($\text{temperature}=0.7$) averaged over $3$ seeds, whereas VisPlay and the ablation variants use greedy decoding ($\text{temperature}=0.0$); on \texttt{Qwen3.5-9B/27B}, Base uses official sampling ($\text{temperature}=1.0$) and self-evolved checkpoints use greedy decoding\footnote{On the off-the-shelf \texttt{Qwen3.5} base models, greedy decoding ($\text{temperature}=0.0$) frequently triggers degenerate repetition loops that exhaust the token limit without producing a final answer; we therefore follow the official recommended sampling configuration for Base.} (full hyperparameters are in the Appendix).

\subsection{Main Results}
\label{sec:exp_main}

\paragraph{Comparison with Self-Evolution Baselines on \texttt{Qwen3-VL-8B-Instruct}.}
\cref{tab:qwen3vl_full_oasis} compares \our\ against parametric self-evolution baselines (Video-Zero~\cite{zhang2026videozero} and VisPlay~\cite{he2025visplay}) over $5$ rounds on \texttt{Qwen3-VL-8B-Instruct} under a matched 32-frame input budget, alongside test-time agent harnesses Video-RSI~\cite{luo2026videorsi} and VideoHarness-RSI (VHRSI)~\cite{xu2026videoharness} (multi-call search over up to $320$ frames around a frozen VLM; setup in Appendix) as system references.
In the five-benchmark full average (F), \our\ improves over the 32-frame base and both self-evolution baselines across all five rounds, reaching a peak average of $52.78\%$ ($+0.57\text{pp}$ at Round 4).
On the shortcut-filtered Video-Oasis (O) subsets, the contrast between methods is more pronounced: Video-Zero drops below the base average from Round 3 onward and VisPlay remains below base across all rounds, whereas \our\ raises the Video-Oasis average from $25.90\%$ (Base) to $27.20\%$ at Round 5 ($+1.30\text{pp}$), outperforming the best round of Video-Zero ($26.08\%$) and VisPlay ($25.72\%$) and achieving the highest 32-frame peak score among all baselines on each shortcut-filtered benchmark.
Comparing full-split (F) and Video-Oasis (O) trajectories also clarifies the round-wise dynamics on VideoMME-Long and Video-Holmes: on VideoMME-Long, R2--R5 trade off accuracy on filtered-out shortcut items ($-1.10\text{pp}$ at R5) for higher accuracy on the visual-dependent Video-Oasis subset ($+1.90\text{pp}$ at R3/R5); on Video-Holmes, both the full split and the non-Oasis subset remain above Base in every round, with the full split tapering slightly after Round 1 ($42.51\% \rightarrow 42.35\%$) while Video-Oasis accuracy rises monotonically from $19.62\%$ to $20.84\%$ ($+1.22\text{pp}$).

\begin{table*}[t]
    \centering
    \caption{
    \textbf{Self-evolution on \texttt{Qwen3.5-9B} and \texttt{Qwen3.5-27B} (3 rounds).}
    \textbf{F}/\textbf{O} and parentheses as in \cref{tab:qwen3vl_full_oasis}; \textbf{bold} is best per backbone.
    }
    \label{tab:main_qwen35}
  
    \setlength{\tabcolsep}{3.0pt}
    \renewcommand{\arraystretch}{1.04}
    \resizebox{\textwidth}{!}{%
    \begin{tabular}{ll*{4}{cc}ccc}
        \toprule
        \multirow{2}{*}{\textbf{Backbone}}
        & \multirow{2}{*}{\textbf{Round}}
        & \multicolumn{2}{c}{\textbf{VideoMME-Long}}
        & \multicolumn{2}{c}{\textbf{Video-Holmes}}
        & \multicolumn{2}{c}{\textbf{LongVideoBench}}
        & \multicolumn{2}{c}{\textbf{LVBench}}
        & \multicolumn{1}{c}{\textbf{MLVU}}
        & \multicolumn{2}{c}{\textbf{Average}} \\
        \cmidrule(lr){3-4}
        \cmidrule(lr){5-6}
        \cmidrule(lr){7-8}
        \cmidrule(lr){9-10}
        \cmidrule(lr){11-11}
        \cmidrule(lr){12-13}
        & & \textbf{F} & \textbf{O}
          & \textbf{F} & \textbf{O}
          & \textbf{F} & \textbf{O}
          & \textbf{F} & \textbf{O}
          & \textbf{F}
          & \textbf{F} & \textbf{O} \\
        \midrule
  
        \multirow{4}{*}{\textbf{Qwen3.5-9B}}
        & Base
        & 56.67 & 31.43
        & 47.09 & \textbf{33.61}
        & 60.71 & 40.45
        & 39.90 & 29.14
        & 61.27
        & 53.13 & 33.66 \\
  
        & R1
        & 57.44 & 29.28
        & \textbf{47.69} & 31.52
        & \textbf{66.19} & \textbf{45.49}
        & 42.54 & 28.38
        & 65.41
        & \textbf{55.85} {\scriptsize $(+2.72)$} & 33.67 {\scriptsize $(+0.01)$} \\
  
        & R2
        & 56.00 & 29.28
        & \textbf{47.69} & 30.90
        & 64.62 & 42.91
        & 40.80 & 26.35
        & \textbf{66.84}
        & 55.19 {\scriptsize $(+2.06)$} & 32.36 {\scriptsize $(-1.30)$} \\
  
        & R3
        & \textbf{58.33} & \textbf{33.46}
        & 46.98 & 29.96
        & 64.32 & 43.46
        & \textbf{43.64} & \textbf{30.54}
        & 65.36
        & 55.73 {\scriptsize $(+2.60)$} & \textbf{34.36} {\scriptsize $(+0.70)$} \\
        \midrule
  
        \multirow{4}{*}{\textbf{Qwen3.5-27B}}
        & Base
        & 62.93 & 38.15
        & 52.73 & \textbf{38.80}
        & 65.17 & 45.00
        & 43.71 & \textbf{31.62}
        & 65.27
        & 57.96 & 38.39 \\
  
        & R1
        & \textbf{64.78} & \textbf{42.97}
        & 51.99 & 37.79
        & 65.74 & 43.46
        & 43.12 & 30.54
        & 66.79
        & 58.48 {\scriptsize $(+0.52)$} & 38.69 {\scriptsize $(+0.30)$} \\
  
        & R2
        & 62.11 & 39.54
        & \textbf{53.84} & 38.73
        & \textbf{66.49} & 44.94
        & \textbf{44.35} & 31.22
        & 68.22
        & \textbf{59.00} {\scriptsize $(+1.04)$} & 38.61 {\scriptsize $(+0.22)$} \\
  
        & R3
        & 63.67 & 42.59
        & 51.88 & 37.58
        & 65.52 & \textbf{45.49}
        & 44.16 & 30.81
        & \textbf{68.68}
        & 58.78 {\scriptsize $(+0.82)$} & \textbf{39.12} {\scriptsize $(+0.73)$} \\
        \bottomrule
    \end{tabular}%
    }
  \end{table*}

\paragraph{Multi-Round Self-Evolution on \texttt{Qwen3.5-9B} and \texttt{Qwen3.5-27B}.}
\cref{tab:main_qwen35} reports the 3-round self-evolution trajectory of \our\ on \texttt{Qwen3.5-9B} and \texttt{Qwen3.5-27B}, showing two main patterns across rounds and benchmarks:
\begin{enumerate}
    \item \textbf{Overall Gains and Cross-Round Progression:} Across both scales, \our\ improves the five-benchmark full average over Base in all three rounds (peaking at $55.85\%$ [$+2.72\text{pp}$] on 9B and $59.00\%$ [$+1.04\text{pp}$] on 27B). Under identical greedy decoding across Rounds 1--3, the Video-Oasis average dips at R2 before reaching its 3-round peak at R3 on both 9B ($33.67\% \rightarrow 32.36\% \rightarrow 34.36\%$, $+0.70\text{pp}$ over Base) and 27B ($38.69\% \rightarrow 38.61\% \rightarrow 39.12\%$, $+0.73\text{pp}$ over Base), while long-horizon full benchmarks (MLVU and LVBench on both scales, and VideoMME-Long on 9B) likewise reach their peaks in R2 or R3 rather than R1.
    \item \textbf{Benchmark-Specific Behavior:} Gains are concentrated on long-horizon temporal and referring benchmarks (LongVideoBench, MLVU, LVBench Full, and VideoMME-Long Oasis on 27B), whereas fine-grained causal/suspense subsets—specifically Video-Holmes Oasis on both scales and LVBench Oasis on 27B—remain below the sampled Base, indicating that dense multi-clue suspense reasoning remains challenging under 32-frame uniform sampling.
\end{enumerate}

\subsection{Ablation Studies}
\label{sec:exp_ablation}

\begin{table}[t]
    \centering
    \caption{
    \textbf{Ablations on Video-Oasis subsets (\texttt{Qwen3-VL-8B-Instruct}, R1--R5).}
    VMME-L: VideoMME-Long; V-Holmes: Video-Holmes; LVB: LongVideoBench.
    w/o Diag.\ removes blind probing and deficit routing; w/o KG replaces ST-KG synthesis with free-form generation; w/o All removes both.
    Parentheses show change vs.\ Base.
    }
    \label{tab:ablation}

    \setlength{\tabcolsep}{2.2pt}
    \renewcommand{\arraystretch}{1.01}
    \resizebox{\columnwidth}{!}{%
    \begin{tabular}{llccccc}
        \toprule
        \textbf{Method}
        & \textbf{R}
        & \textbf{VMME-L}
        & \textbf{V-Holmes}
        & \textbf{LVB}
        & \textbf{LVBench}
        & \textbf{Avg.} \\
        \midrule

        Base
        & --
        & 27.63
        & 19.62
        & 32.35
        & 24.01
        & 25.90 \\
        \midrule

        \multirow{5}{*}{\textbf{\our}}
        & R1
        & 28.14
        & 20.01
        & 32.41
        & 23.92
        & 26.12 {\scriptsize $(+0.22)$} \\

        & R2
        & 28.64
        & 20.08
        & 31.61
        & 24.10
        & 26.11 {\scriptsize $(+0.21)$} \\

        & R3
        & 29.53
        & 20.49
        & 32.78
        & 25.05
        & 26.96 {\scriptsize $(+1.06)$} \\

        & R4
        & 29.40
        & 20.60
        & \textbf{33.03}
        & 25.45
        & 27.12 {\scriptsize $(+1.22)$} \\

        & R5
        & 29.53
        & \textbf{20.84}
        & 32.90
        & \textbf{25.54}
        & \textbf{27.20} {\scriptsize $(+1.30)$} \\
        \midrule

        \multirow{5}{*}{w/o Diag.}
        & R1
        & 27.38
        & 18.79
        & 30.57
        & 24.05
        & 25.20 {\scriptsize $(-0.70)$} \\

        & R2
        & 27.38
        & 18.58
        & 31.49
        & 22.70
        & 25.04 {\scriptsize $(-0.86)$} \\

        & R3
        & 28.52
        & 19.00
        & 30.94
        & 23.51
        & 25.49 {\scriptsize $(-0.41)$} \\

        & R4
        & 29.66
        & 19.00
        & 30.94
        & 22.84
        & 25.61 {\scriptsize $(-0.29)$} \\

        & R5
        & 28.52
        & 18.89
        & 30.76
        & 22.03
        & 25.05 {\scriptsize $(-0.85)$} \\
        \midrule

        \multirow{5}{*}{w/o KG}
        & R1
        & 27.76
        & 19.94
        & 32.04
        & 24.19
        & 25.98 {\scriptsize $(+0.08)$} \\

        & R2
        & 28.14
        & 19.21
        & 32.04
        & 25.27
        & 26.17 {\scriptsize $(+0.27)$} \\

        & R3
        & 29.28
        & 18.89
        & 31.86
        & 25.27
        & 26.33 {\scriptsize $(+0.43)$} \\

        & R4
        & 27.00
        & 19.83
        & 32.78
        & 25.41
        & 26.26 {\scriptsize $(+0.36)$} \\

        & R5
        & 27.00
        & 20.67
        & 31.49
        & 24.86
        & 26.01 {\scriptsize $(+0.11)$} \\
        \midrule

        \multirow{5}{*}{w/o All}
        & R1
        & 28.90
        & 18.06
        & 30.57
        & 23.38
        & 25.23 {\scriptsize $(-0.67)$} \\

        & R2
        & \textbf{30.04}
        & 18.79
        & 30.76
        & 23.38
        & 25.74 {\scriptsize $(-0.16)$} \\

        & R3
        & 28.90
        & 18.79
        & 30.02
        & 22.97
        & 25.17 {\scriptsize $(-0.73)$} \\

        & R4
        & 27.00
        & 19.62
        & 29.28
        & 24.05
        & 24.99 {\scriptsize $(-0.91)$} \\

        & R5
        & 25.86
        & 18.27
        & 31.68
        & 24.86
        & 25.17 {\scriptsize $(-0.73)$} \\
        \bottomrule
    \end{tabular}%
    }
\end{table}

\begin{figure*}[t]
    \centering
    \includegraphics[width=0.98\textwidth]{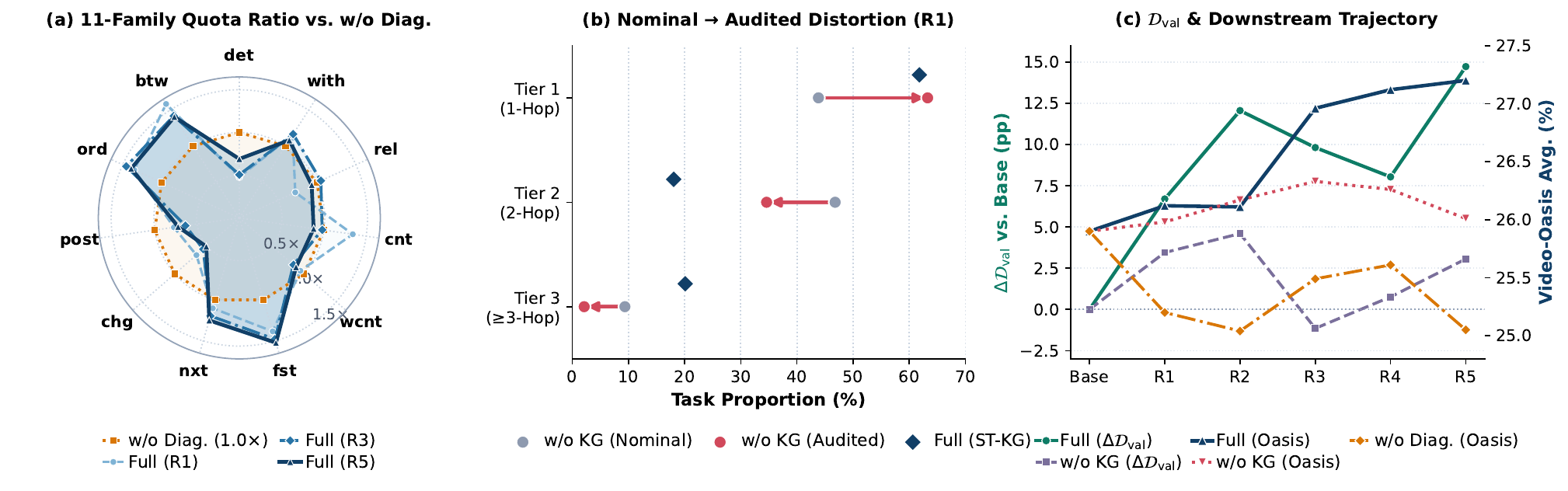}
    \caption{
    \textbf{Mechanism analysis of \our\ on \texttt{Qwen3-VL-8B-Instruct}.}
    \textbf{(a) 11-Family Quota Ratio vs.\ w/o Diag.\ (R1/R3/R5):} Per-round training share relative to the corresponding-round w/o Diag.\ ($1.0\times$ circle) shows that $\mathcal{D}_{\mathrm{val}}$ routing suppresses over-abundant single-event queries (\texttt{det}), contracts mastered local counting (\texttt{cnt}) after R1, and expands multi-hop temporal structures (\texttt{fst}, \texttt{nxt}, \texttt{ord}, \texttt{btw}) across the 5-round evolution.
    \textbf{(b) Nominal $\rightarrow$ Audited Distortion (R1):} Semantic auditing of w/o KG exposes \emph{label disguise}, shifting actual task share from nominal Tier-2/3 back to Tier-1 and reducing true Tier-3 chains compared to Full (ST-KG).
    \textbf{(c) $\mathcal{D}_{\mathrm{val}}$ \& Downstream Trajectory (R1--R5):} Full reaches a 5-round peak in both $\Delta\mathcal{D}_{\mathrm{val}}$ ($+14.7\text{pp}$, left axis) and the downstream Video-Oasis average ($27.20\%$, right axis) at R5, whereas on Video-Oasis w/o KG regresses after R3 and w/o Diag.\ remains below Base.
    }
    \label{fig:ablation_mechanism}
\end{figure*}

To evaluate the contribution and mechanism of each component in \our\ on visual-dependent queries, we ablate three variants over all five rounds (R1--R5) on \texttt{Qwen3-VL-8B-Instruct} under the Video-Oasis~\cite{videooasis} subsets (\cref{tab:ablation}; \cref{fig:ablation_mechanism}): \textbf{w/o Diag.} removes both the 0-frame blind probe and $\mathcal{D}_{\mathrm{val}}$ deficit routing, \textbf{w/o KG} replaces ST-KG motif compilation with end-to-end free-form VLM generation while retaining the full diagnosis pipeline, and \textbf{w/o All} removes both.

\paragraph{Effect of Self-Diagnosis.}
Because single-event observations naturally yield more candidate subgraphs than multi-event chains and roughly half of raw ST-KG candidates ($48.6\%$--$55.2\%$ across R1--R5; see Appendix) are text-solvable under the 0-frame blind probe, disabling self-diagnosis in w/o Diag.\ (\cref{sec:method_diagnosis,eq:quota_allocation}) leaves training dominated by unfiltered Tier-1 single-hop items ($\sim 65\%$--$68\%$) while under-sampling Tier-3 chains ($\sim 14\%$--$17\%$).
Comparing the per-round 11-family training share of \our\ relative to w/o Diag.\ (\cref{fig:ablation_mechanism}a; R1--R5 distributions in Appendix) shows that $\mathcal{D}_{\mathrm{val}}$ routing keeps over-abundant single-event attribute queries (\texttt{det}) well below w/o Diag., contracts local skills across rounds as their diagnostic accuracy rises (\texttt{cnt} $-5.8\text{pp}$ and \texttt{with} $-2.3\text{pp}$ from R1 to R5, for a net $-4.7\text{pp}$ Tier-1 reduction), and reallocates quota toward multi-hop families (\texttt{fst}, \texttt{nxt}, \texttt{ord}, and \texttt{btw}).
This sustains a higher Tier-3 training share across R3--R5 ($22.5\%$--$24.0\%$) and raises $\mathcal{D}_{\mathrm{val}}$ accuracy across both Tier-1 ($41.5\% \rightarrow 63.7\%$) and Tier-3 ($31.1\% \rightarrow 40.0\%$; per-family R1--R5 trajectories in Appendix).
Without shortcut filtering and deficit routing (\cref{tab:ablation}, \cref{fig:ablation_mechanism}c), w/o Diag.\ remains below Base ($25.90\%$) across all five rounds ($25.05\%$ at R5, vs.\ $27.20\%$ for \our) despite training on more than twice as many items per round.

\paragraph{Effect of Spatio-Temporal Knowledge Graph Grounding.}
Without explicit ST-KG topologies, w/o KG exhibits two structural bottlenecks that limit the effectiveness of self-diagnosis (\cref{fig:ablation_mechanism}b):
(i) \emph{multi-hop starvation}, where $64.7\%$--$66.1\%$ of all free-form candidates (and $89.9\%$--$94.3\%$ on \texttt{ord} across R1--R5) fail the 0-frame blind probe due to linguistic shortcuts (whereas ST-KG grounding passes $55.5\%$--$68.8\%$ of Tier-3 candidates, $5.2\times$--$7.2\times$ higher than free-form; full 5-round statistics in Appendix), causing w/o KG's nominal Tier-3 share to drop from $9.4\%$ in R1 to $6.5\%$ by R5; and
(ii) \emph{label disguise}, where R1 semantic auditing shows that most surviving nominal Tier-2 and Tier-3 items degenerate into single-frame attribute or spatial preposition queries (item-level breakdown in the Appendix), shifting Tier-1 share from $43.8\%$ to $63.3\%$ and reducing true Tier-3 chains from $9.4\%$ to $2.1\%$.
On $\mathcal{D}_{\mathrm{val}}$ (\cref{fig:ablation_mechanism}c), w/o KG's disguised probe set starts with an inflated base score and fluctuates without downstream transfer, whereas \our\ dips slightly at R3--R4 before reaching a 5-round overall $\mathcal{D}_{\mathrm{val}}$ peak of $+14.7\text{pp}$ at R5.
On Video-Oasis (\cref{tab:ablation}, \cref{fig:ablation_mechanism}c), w/o KG plateaus at R3 ($26.33\%$) and declines to $26.01\%$ at R5, while w/o All stays below Base across all rounds ($25.17\%$ at R5).
Comparing unfiltered full benchmarks against Video-Oasis across these ablations also reveals a \emph{ranking inversion} (detailed in the Appendix): w/o KG and w/o All achieve higher nominal full-split averages in later rounds by fitting text-solvable items, but fall behind \our\ once those shortcuts are removed on Video-Oasis.

\section{Conclusion}
\label{sec:conclusion}

We presented \our, a closed-loop video self-evolution framework that improves Video LLMs using only unlabeled videos. To bridge task generation and capability evaluation, \our\ unifies coarse-to-fine ST-KG task synthesis and video-disjoint capability diagnosis over shared three-tier spatio-temporal graph motifs, steering supervision toward underdeveloped multi-hop structures while filtering text-solvable shortcuts via zero-frame blind probing and optimizing the policy with graph-verified GRPO rewards without external teachers. Experiments across three model scales, up to five recursive rounds, and five full benchmarks alongside four Video-Oasis shortcut-filtered subsets demonstrate the effectiveness of coupling structured knowledge grounding with capability-aware routing for self-evolving video reasoning.

\clearpage
{
    \small
    \bibliographystyle{ieeenat_fullname}
    \bibliography{main}
}

\clearpage
\appendix
\section*{Appendix}

\definecolor{tabhead}{RGB}{235, 241, 248}
\definecolor{tabsec}{RGB}{242, 244, 247}
\definecolor{tier1bg}{RGB}{247, 250, 254}
\definecolor{tier2bg}{RGB}{254, 250, 243}
\definecolor{tier3bg}{RGB}{242, 250, 246}
\definecolor{oursrow}{RGB}{240, 247, 252}
\definecolor{ourspeak}{RGB}{226, 240, 250}
\definecolor{warnrow}{RGB}{253, 243, 242}

This supplementary material provides:
(1) formal definitions, subgraph structures, compilation templates, and benchmark mappings for the 11 spatio-temporal motif families in $\mathcal{F}$ (\cref{sec:supp_motifs});
(2) complete implementation, training, and evaluation hyperparameters (\cref{sec:supp_hyperparams}); and
(3) comprehensive 5-round 11-family training evolution, diagnostic trajectories, and extended ablation analyses on \texttt{Qwen3-VL-8B-Instruct} (\cref{sec:supp_ablations}).

\section{Three-Tier Spatio-Temporal Motif Space and Capability Taxonomy}
\label{sec:supp_motifs}

\paragraph{Formal Definitions and Compilation Templates of the 11 Motif Families.}
In \cref{sec:method_kg} of the main paper, \our\ organizes the shared capability and task space $\mathcal{F}$ ($|\mathcal{F}|=11$) into three progressive tiers according to relational hop complexity over the two-layer Spatio-Temporal Knowledge Graph $\mathcal{G}_V = (\mathcal{V}, \mathcal{E})$. Let $P$ denote an entity anchored by an appearance-disambiguated referring expression (e.g., \emph{``the man in the blue shirt''}), $S$ a scene anchor, $A$ and $B$ earlier and later event actions, $O$ an interacted object, $N$ a graph-derived instance count, and $E_1, E_2, E_3$ chronologically ordered coarse event summaries. \cref{tab:supp_11_motifs} details the subgraph topology, compiled question stem template, ground-truth answer source, and distractor construction strategy for each of the $11$ motif families.

\begin{table*}[t]
    \centering
    \caption{
    \textbf{Complete specification of the 11 spatio-temporal graph motif families ($\mathcal{F}$) across the three hop tiers.}
    Each motif family $f \in \mathcal{F}$ simultaneously defines the ST-KG subgraph structure for grounded MCQ compilation and the capability coordinate evaluated on the frozen video-disjoint diagnostic set $\mathcal{D}_{\mathrm{val}}$.
    }
    \label{tab:supp_11_motifs}
    \small
    \setlength{\tabcolsep}{4.5pt}
    \renewcommand{\arraystretch}{1.16}
    \resizebox{\textwidth}{!}{%
    \begin{tabular}{llp{3.6cm}p{4.8cm}p{3.7cm}}
        \toprule
        \rowcolor{tabhead}
        \textbf{Tier} & \textbf{Motif ($f$)} & \textbf{ST-KG Subgraph Evidence} & \textbf{Compiled Question Stem Template} & \textbf{Answer \& Graph Distractor Source} \\
        \midrule
        \rowcolor{tier1bg}
        & \texttt{det}
        & Atomic visual fact node on a single fine event card
        & Observer-grounded fact query anchored to $P$ (e.g., \emph{``What is $P$ holding/wearing?''})
        & Target fact value; competing entity attributes across $\mathcal{G}_V$ \\
        \rowcolor{tier1bg}
        & \texttt{with}
        & Intra-scene co-occurrence edge $\mathcal{E}_{\mathrm{co}}$ within an anchored event
        & \emph{``Who/What is with $P$ at $S$ (or when $P$ does $A$)?''}
        & Co-present entity in the same event; entities from other events \\
        \rowcolor{tier1bg}
        & \texttt{rel}
        & Directed interaction edge $\mathcal{E}_{\mathrm{act}}$ ($P_1 \rightarrow P_2$) in one event
        & \emph{``What does $P_1$ do with $P_2$?''}
        & Directed interaction predicate; competing action predicates in $\mathcal{G}_V$ \\
        \rowcolor{tier1bg}
        & \texttt{cnt}
        & Intra-event entity count group ($N \ge 2$)
        & \emph{``How many [entity class] are shown at $S$?''}
        & Exact count $N$; fine-grained adjacent numeric distractors ($N \pm 1, 2$) \\
        \rowcolor{tier1bg}
        \multirow{-9}{*}{\textbf{Tier 1 (1-Hop)}}
        & \texttt{wcnt}
        & Intra-event entity count group ($N \ge 2$) under wide-margin options
        & \emph{``How many [entity class] are shown (at $S$)?''}
        & Exact count $N$; wide-margin numeric distractors ($|\Delta| \ge 3$) \\
        \midrule
        \rowcolor{tier2bg}
        & \texttt{fst}
        & Temporal debut order across 4 distinct graph entities
        & \emph{``Who/Which out of these options appears first in the video?''}
        & Earliest debuting entity; 3 real entities debuting in strictly later events \\
        \rowcolor{tier2bg}
        & \texttt{nxt}
        & Identity persistence edge $\mathcal{E}_{\mathrm{id}}$ linking $P$ across $c_i \rightarrow c_j$
        & \emph{``After $P$ does $A$, what do they do (or what happens to it) next?''}
        & Subsequent action $B$ in $c_j$; actions from non-target events \\
        \rowcolor{tier2bg}
        & \texttt{chg}
        & Identity edge $\mathcal{E}_{\mathrm{id}}$ ($c_i \rightarrow c_j$) + atomic visual fact in later event $c_j$
        & \emph{``After $P$ does $A$, [late visual fact query in $c_j$]?''}
        & Post-action attribute/state in $c_j$; earlier or competing states \\
        \rowcolor{tier2bg}
        \multirow{-7}{*}{\textbf{Tier 2 (2-Hop)}}
        & \texttt{post}
        & Identity edge $\mathcal{E}_{\mathrm{id}}$ ($c_i \rightarrow c_j$) + directed interaction edge $\mathcal{E}_{\mathrm{act}}$ in $c_j$
        & \emph{``After $P$ does $A$, what do they do to $O$?''}
        & Later interaction on $O$ in $c_j$; competing interactions \\
        \midrule
        \rowcolor{tier3bg}
        & \texttt{ord}
        & Chronological chain $c_{i_1} \rightarrow c_{i_2} \rightarrow c_{i_3}$ along $\mathcal{E}_{\mathrm{temp}}$
        & \emph{``What is the correct order of these events: 1.\ $E_{\pi_1}$ 2.\ $E_{\pi_2}$ 3.\ $E_{\pi_3}$?''}
        & True temporal permutation $(\pi_1, \pi_2, \pi_3)$; 3 distinct permutations \\
        \rowcolor{tier3bg}
        \multirow{-2}{*}{\textbf{Tier 3 ($\ge$3-Hop)}}
        & \texttt{btw}
        & Chronological triplet $c_{i_1} \rightarrow c_{i_2} \rightarrow c_{i_3}$ along $\mathcal{E}_{\mathrm{temp}}$
        & \emph{``What happens between $E_1$ and $E_3$?''}
        & Intermediate event $E_2$; events outside $[t_{0,i_1}, t_{1,i_3}]$ \\
        \bottomrule
    \end{tabular}%
    }
\end{table*}

\begin{figure*}[t]
    \centering
    \includegraphics[width=\textwidth]{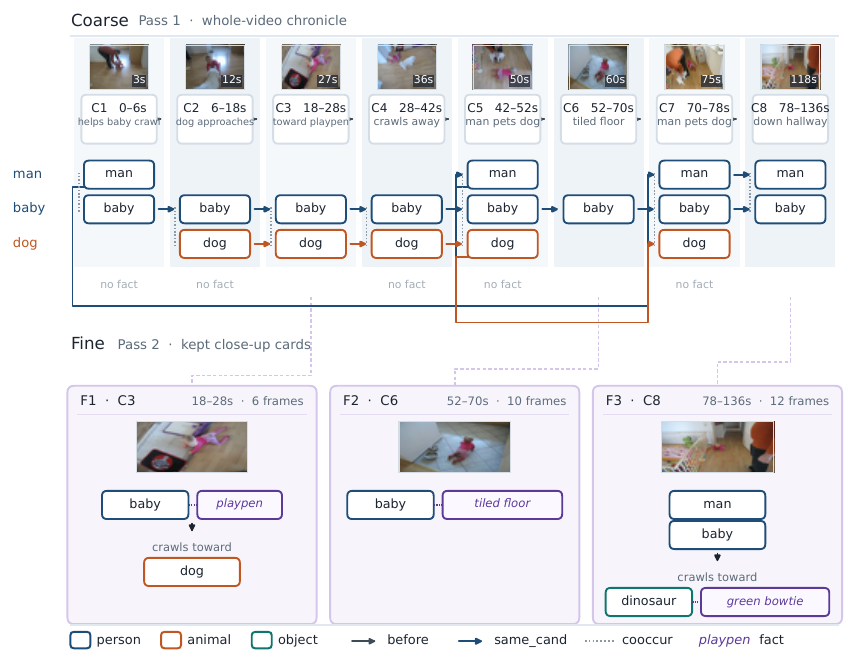}
    \caption{
    \textbf{Two-layer ST-KG for video \texttt{13144870414} (Qwen3-VL-8B-Instruct, round 2).}
    \textbf{Top:} coarse chronicle. A node in a column is an \texttt{in} edge; dotted ticks are \texttt{cooccur}; header chevrons are \texttt{before}; colored links are \texttt{same\_cand}, with a skipped column routed under the band. \textbf{Bottom:} kept fine cards. A $\downarrow$ label is \texttt{acts\_on}; italic text is the atomic fact (\texttt{about}). Dashed lines attach each fine card to its coarse event. The other five events were fine-observed and dropped because they produced no fact. Photographs are frames from the source video at the printed time.
    }
    \label{figs:stkg_example}
\end{figure*}

\paragraph{Example Spatio-Temporal Knowledge Graph.}
\cref{figs:stkg_example} separates the two observation layers for video \texttt{13144870414} (\texttt{Qwen3-VL-8B-Instruct}, round 2, $136$s) before fusion. The coarse pass is the whole-video chronicle: eight events, with person and animal mentions, temporal precedence, co-occurrence, and identity, and with no directed predicates or facts. The fine pass inspects every event at close range. Five looks return no atomic fact. The three kept cards add \texttt{acts\_on} predicates and fact nodes; the stuffed dinosaur occurs only on the fine card of C8. Spans are rounded to the nearest second. Each photograph is one frame taken from the source video inside that span, at the printed timestamp. Fusion then combines the coarse timeline and the fine cards into $\mathcal{G}_V$.

\paragraph{Compilation Procedure.}
MCQ stems and their reference answers are filled from $\mathcal{G}_V$ by the templates in \cref{tab:supp_11_motifs}. The VLM only writes the observation graph. It does not freely author the question. Round $t$ follows \cref{sec:method_acquisition}:
\begin{enumerate}
    \item \textbf{Route.} From $C^{(t-1)}$, set $w_f^{(t)}=\max(0.05,\,1-c_f^{(t-1)})$ and the target quota $Q_f^{(t)}$ in \cref{eq:quota_allocation} before subgraph extraction for families with at least $10$ probes on $\mathcal{D}_{\mathrm{val}}$. Scarce families with fewer than $10$ probes on $\mathcal{D}_{\mathrm{val}}$ (\texttt{fst} and \texttt{chg}) are not throttled by $1 - c_f^{(t-1)}$. These weights expand extraction of weak families and contract extraction of mastered ones: each family's per-video extraction cap is scaled by its target quota $Q_f^{(t)}$ and bounded above by $4$ items per motif family (never a flat $4$ per family).
    \item \textbf{Coarse chronicle.} Uniformly sample the full video (at most $128$ frames, no denser than one frame every two seconds) and ask $\pi_{\theta}^{(t-1)}$ for a timestamped event list.
    \item \textbf{Prune.} Drop low-confidence, text-card, talking-head, and fragmented events before the close-up pass.
    \item \textbf{Fine cards.} For each retained event, sample up to $12$ frames inside its interval and ask for a close-up card conditioned on that event's entity list and persistent IDs.
    \item \textbf{Fuse.} Copy fine entities onto the coarse timeline and keep atomic facts on the fine cards, producing $\mathcal{G}_V$ with the four edge types in \cref{sec:method_kg}.
    \item \textbf{Instantiate.} Under $Q_f^{(t)}$, match a subgraph for every family in $\mathcal{F}$, fill the stem in \cref{tab:supp_11_stems} from the node strings, set the reference answer to the corresponding graph field, and take three distractors from competing nodes of the same type.
    \item \textbf{Filter.} Apply the rule checks below and the three-rollout zero-frame blind probe. A candidate survives only if fewer than two of the three text-only guesses hit the reference letter.
    \item \textbf{Allocate.} Retain all verified candidates from scarce families ($< 10$ diagnostic probes or supply below $Q_f^{(t)}$), cap abundant families at $Q_f^{(t)}$, and redistribute any residual budget in proportion to $w_f^{(t)}$. Balance and shuffle option letters to form $\mathcal{D}_{\mathrm{train}}^{(t)}$.
\end{enumerate}

\begin{table*}[t]
    \centering
    \caption{
    \textbf{Inputs and JSON fields of the two observation calls.}
    Both calls receive timestamped frames and must return JSON only. Neither call receives a question to answer.
    }
    \label{tab:supp_observe_io}
    \small
    \setlength{\tabcolsep}{6pt}
    \renewcommand{\arraystretch}{1.15}
    \begin{tabular}{p{1.5cm}p{6.4cm}p{7.6cm}}
        \toprule
        \rowcolor{tabhead}
        \textbf{Call} & \textbf{Input} & \textbf{Fields written into $\mathcal{G}_V$} \\
        \midrule
        Coarse & Whole-video frames and their timestamps & $t_0,t_1$, scene, one-sentence action, entity id (P-id), local slot, appearance name, role, confidence \\
        Fine & Up to $12$ frames inside one event, plus that event's entity list and P-ids & Refined entity mentions, directed predicate (\texttt{acts\_on}), and an atomic visual fact with its value \\
        \bottomrule
    \end{tabular}
\end{table*}

The reference answer is the selected graph field, not a label produced by a second model. On the video in \cref{figs:stkg_example}, the fine card records that the baby in the pink outfit \emph{crawls toward} the white dog. The \texttt{rel} row of \cref{tab:supp_11_stems} therefore asks ``What does the baby in pink outfit do with the white fluffy dog?'', with reference answer \emph{crawls toward}. The other three options (\emph{pets}, \emph{helps}, \emph{crawls away from}) are competing predicates already present in $\mathcal{G}_V$. The weights $w_f^{(t)}$ and quotas $Q_f^{(t)}$ are fixed from $C^{(t-1)}$ before subgraph extraction; after the blind probe, verified candidates are cut to those quotas (\cref{sec:method_acquisition,sec:supp_hyperparams}).

\begin{table*}[t]
    \centering
    \caption{
    \textbf{Exact stem, reference answer, and distractors for all $11$ families.}
    Each row is filled by the same rule: read the listed graph field, insert it into the stem, and attach three distractors of the same type. Braces are graph fields. $P$ is an entity mention, $S$ a scene, $A$ an earlier role, $O$ an object, and $E_i$ an event phrase.
    }
    \label{tab:supp_11_stems}
    \small
    \setlength{\tabcolsep}{4pt}
    \renewcommand{\arraystretch}{1.12}
    \begin{tabular}{p{1.15cm}p{7.3cm}p{3.5cm}p{3.6cm}}
        \toprule
        \rowcolor{tabhead}
        \textbf{Family} & \textbf{Stem} & \textbf{Reference answer} & \textbf{Three distractors} \\
        \midrule
        \texttt{det} & Fact question stored on the fine card; it must name the entity it asks about & Fact answer on that card & Other fact answers in $\mathcal{G}_V$ \\
        \texttt{with} & ``Who is with $P$ at the $S$?'' if both are people, else ``What is with $P$ at the $S$?'' If $S$ is empty, ``\ldots\ when $P$ \emph{role}?'' & The other entity on the co-occurrence edge & Entities from the same card, else from other events \\
        \texttt{rel} & ``What does $P_1$ do with $P_2$?'' & Directed predicate on the \texttt{acts\_on} edge & Other predicates in $\mathcal{G}_V$ \\
        \texttt{cnt} & ``How many \emph{class} are shown at the $S$?'' (drop ``at the $S$'' if the scene is empty) & Exact count $N$ & Adjacent numbers $N\pm 1$, $N\pm 2$ \\
        \texttt{wcnt} & ``How many \emph{class} are shown at the $S$?'' (same stem as \texttt{cnt}) & Exact count $N$ & Numbers at least $3$ away from $N$ (spanning both smaller and larger values when $N \ge 5$) \\
        \texttt{fst} & ``Who out of these options is shown first?'' for a person; otherwise ``Which of these options appears first?'' The stem does not name the candidates & Earliest debuting entity & Three real entities that debut strictly later \\
        \texttt{nxt} & ``After the $P$ $A$, what do they do next?'' for a person; otherwise ``\ldots, what happens to it next?'' & Role of the same entity in the later event & Roles from non-target events \\
        \texttt{chg} & ``After the $P$ $A$, \emph{fact question}?'' where the fact question is copied from the later fine card with its trailing question mark removed & Answer of that later fact & Other fact answers in $\mathcal{G}_V$ \\
        \texttt{post} & ``After the $P$ $A$, what do they do to the $O$?'' & ``\emph{predicate} the $O$'' from the later \texttt{acts\_on} edge & Other \emph{predicate}+object strings in $\mathcal{G}_V$ \\
        \texttt{ord} & ``What is the correct order of these events: 1.\ $E_{a}$ 2.\ $E_{b}$ 3.\ $E_{c}$?'' The listed order is a permutation of the true order & True index order, e.g.\ ``1, 3, 2'' & Three other permutations of the same event list \\
        \texttt{btw} & ``What happens between $E_1$ and $E_3$?'' & Intermediate event phrase $E_2$ & Event phrases outside $[t_0(E_1), t_1(E_3)]$ \\
        \bottomrule
    \end{tabular}
\end{table*}

\paragraph{Shared Observation and Blind-Probe Prompts.}
All $11$ families are built from the same two observation prompts and then filtered by the same zero-frame guess. The listings below are \emph{condensed examples} of those prompts, shown for illustration: formatting, the JSON schema examples, and repeated instructions are abridged, and the verbatim prompts are those in the released code. Fields in braces are filled from the video; the model must return JSON only.

\begin{table*}[t]
    \centering
    \caption{\textbf{Coarse-chronicle prompt} (condensed example), sent with the whole-video frames for every family.}
    \label{tab:supp_prompt_coarse}
    \scriptsize
    \begin{tabular}{@{}p{0.97\textwidth}@{}}
        \toprule
        You watch labeled frames that cover the WHOLE unlabeled video. Write English. Do not invent off-screen events. JSON only, with key \texttt{events}. Each event has \texttt{t0}, \texttt{t1}, \texttt{one\_scene}, \texttt{text\_card}, \texttt{talking\_head}, \texttt{scene}, \texttt{sentence}, \texttt{entities}, and \texttt{confidence}. Each entity has \texttt{id}, \texttt{slot}, \texttt{name}, \texttt{kind}, and \texttt{role}.\par
        This is a timestamped chronicle for the whole video, not a plot essay and not a quiz. Use the times printed on the frames. Do not invent a clock. Each event is one continuous setting and one stretch of action. It may last as long as that setting stays the same. Do not slice one scene into short clips. If consecutive frames jump to an unrelated setting, start a new event. Do not glue them. \texttt{one\_scene} is true only if that event stays in one setting. \texttt{text\_card} is true if that stretch is almost only titles, credits, or captions. \texttt{talking\_head} is true only if that stretch is almost only someone speaking to the camera. \texttt{scene} is two to five words for where that event happens, not the action; reuse the same wording whenever the video returns to that place. \texttt{sentence} is at most two short lines of who is in view and what they do in that event. \texttt{name} is how to tell this entity apart (clothing, held object, species), never ``person 1''. \texttt{id} is a global person id for the whole chronicle (\texttt{P1}, \texttt{P2}, \ldots). Reuse the same id when this is someone already listed in an earlier event. A new individual gets the next P number. Never give one id to two different people. A crowd or group does not get an id. Do not restart numbering at \texttt{P1} on each event. \texttt{slot} is local to this event (\texttt{E1}, \texttt{E2}); two events may both use \texttt{E1} for different people. List every person and animal a viewer can point at, plus the objects they use. \texttt{kind} is person, animal, or object. \texttt{role} is a short verb phrase of what that entity does, one action, written for every entity; if it is only present and still, say so. Never leave \texttt{role} empty. Cover the video in time order. Prefer fewer clean events over many overlapping ones. Do not write quiz items, fact questions, or answers.\par
        User message: ``Whole video duration \{duration\}s. \{n\_frames\} frames. Frame times (seconds): \{times\}. Write the timestamped chronicle. JSON only.'' \\
        \bottomrule
    \end{tabular}
\end{table*}

\begin{table*}[t]
    \centering
    \caption{\textbf{Fine-observation prompt} (condensed example), sent once per retained event for every family.}
    \label{tab:supp_prompt_fine}
    \scriptsize
    \begin{tabular}{@{}p{0.97\textwidth}@{}}
        \toprule
        You watch frames from ONE event of an unlabeled video. Write English. Do not invent off-screen events. JSON only, with keys \texttt{talking\_head}, \texttt{one\_scene}, \texttt{text\_card}, \texttt{span}, \texttt{scene}, \texttt{sentence}, \texttt{entities}, \texttt{relations}, \texttt{facts}, and \texttt{confidence}. An entity has \texttt{id}, \texttt{slot}, \texttt{name}, \texttt{kind}, and \texttt{role}. A relation has \texttt{subject}, \texttt{predicate}, and \texttt{object}, using slot ids. A fact has \texttt{question}, \texttt{answer}, and \texttt{about}.\par
        Fill every field from the frames. \texttt{one\_scene} is true only if these frames are one continuous setting and one stretch of action. \texttt{text\_card} is true if the clip is almost only titles, credits, or captions. \texttt{scene} is two to five words for where this is; not the action and not a shot type; use the same wording every time the same place comes back. \texttt{sentence} is at most two short lines of who is in view and what each is doing in this one scene. \texttt{name} tells this entity apart here and is never ``person 1''. List every distinct entity a viewer can point at: each person, each animal, and the objects being used or held. \texttt{kind} is person, animal, or object. \texttt{role} is a short verb phrase of what that entity does; if it is only present and still, say so. Never leave \texttt{role} empty. \texttt{relations} say who does what to whom. \texttt{predicate} is a short verb phrase. Only pairs visible in these frames are allowed; leave the list empty if no two entities interact. \texttt{facts} are one to three checkable details a viewer of these frames can name (count, object, place, or visible state). Each fact is about one entity. The question must name that entity as it appears here. The answer is a short phrase, not a sentence, and not a restatement of words already in the question. If several entities share a kind, write a parallel fact for more than one of them. If two similar entities are in view, each question must say which one. Do not write a fact whose answer is overlay text, a title, or credits. \texttt{talking\_head} is true only if the clip is almost only someone speaking to the camera. If nothing specific is visible, or \texttt{one\_scene} is false, or \texttt{text\_card} is true, set \texttt{facts} to an empty list. Do not put clock times in a question. Do not write reason items that need another clip. If the user message lists the chronicle census for this clip, that is the identity of this span: keep the same slot and id when a listed individual is in these frames, keep the name unless the frames clearly contradict it, omit a listed individual who is not in the frames, and give someone extra a new slot after the last E number and no id.\par
        User message: ``Window \{draft\_id\}: [\{t0\}s, \{t1\}s]. Chronicle of this clip: \{beat\_hint\}. Write detail facts visible in these frames. Phrase them for THIS footage. JSON only.'' \\
        \bottomrule
    \end{tabular}
\end{table*}

\begin{table*}[t]
    \centering
    \caption{\textbf{Zero-frame guess prompt} (condensed example), applied to the MCQs of all $11$ families.}
    \label{tab:supp_prompt_guess}
    \scriptsize
    \begin{tabular}{@{}p{0.97\textwidth}@{}}
        \toprule
        You are given a numbered list of multiple-choice questions about a video you cannot see. You must still choose the single most plausible option for every question, guessing from the wording alone. JSON only, with key \texttt{answers}. Each item has \texttt{tid}, \texttt{answer}, and \texttt{confidence}. One object per question, with the same \texttt{tid} as given. \texttt{answer} must be exactly one option letter. Never leave it empty. Never refuse. Guess even when unsure. \texttt{confidence} is in $[0,1]$ and says how much better than a coin flip the guess feels. Do not explain.\par
        User message: the condition string and the numbered questions. ``Guess every one. JSON only.''\par
        Three rollouts use this prompt with no frames attached. The first rollout is greedy (temperature $0$); the next two are sampled at temperature $0.8$. The candidate is discarded when at least two of the three guessed letters equal the reference answer. \\
        \bottomrule
    \end{tabular}
\end{table*}

\paragraph{Structural Quality Controls.}
During ST-KG construction (Pass 1), low-confidence, text-only, talking-head, or fragmented montage segments are pruned before fine-grained observation. Every compiled MCQ requires exactly four options ($\text{A--D}$) mined from nodes of the same semantic type within $\mathcal{G}_V$. Rule-based validity checks enforce that:
(i) referring queries (\texttt{det}) with $\ge 2$ co-existing same-class entities must include a distinctive visual appearance descriptor in the stem;
(ii) \texttt{with} queries must be anchored to a specific scene $S$ or action $A$ (unanchored whole-video co-occurrence is rejected);
(iii) \texttt{rel} requires an explicit directed predicate edge rather than mere spatial proximity;
(iv) \texttt{nxt}, \texttt{chg}, and \texttt{post} require verified persistent entity IDs ($\text{P-IDs}$) across non-overlapping event intervals ($t_{1,i} < t_{0,j}$); and
(v) any candidate exhibiting stem--option lexical overlap or timestamp leakage is discarded prior to the zero-frame blind probe (conducted across $3$ text-only rollouts: one greedy trial at temperature $0$ and two stochastic trials at temperature $0.8$).

\paragraph{Benchmark Sub-Skill Mapping and Empirical Diagnosis of Conventional Video RSI.}
To evaluate how existing self-evolution methods align with downstream reasoning demands (\cref{fig:intro} in the main paper), we map the official task annotations of the five evaluation benchmarks (VideoMME-Long, Video-Holmes, LongVideoBench, LVBench, and MLVU) onto our 11-skill taxonomy (excluding holistic summary, theme, or global anomaly categories outside the 11 event-motif families, yielding $6{,}338$ mapped Full items and $2{,}042$ mapped Video-Oasis items as the denominators of the demand distributions in \cref{tab:supp_train_dist}):
\texttt{det} covers single-event object/attribute/action recognition and OCR (e.g., Video-MME Attribute/Action Perception, LongVideoBench L1 perception, MLVU Plot/Needle);
\texttt{with} maps to scene-anchored entity co-occurrence (LongVideoBench TOS);
\texttt{rel} maps to intra-scene spatial/interaction reasoning (Video-MME Spatial Reasoning);
\texttt{cnt} maps to fine-grained instance counting (Video-MME Counting);
\texttt{wcnt} maps to wide-margin / action-frequency counting (MLVU Action Count);
\texttt{fst} maps to initial entity/event debut ordering (LongVideoBench O3O);
\texttt{nxt} maps to cross-event temporal/object progression (Video-MME Temporal Reasoning, LongVideoBench SOS/T3E/T3O);
\texttt{chg} maps to state/causal transitions (Video-MME Action Reasoning, LongVideoBench SAA/TAA, Video-Holmes IMC/TCI);
\texttt{post} maps to post-event subsequent interactions (LongVideoBench E3E);
\texttt{ord} maps to multi-event chronological ordering (Video-MME Temporal Perception, LongVideoBench SSS, MLVU Order, Video-Holmes TA); and
\texttt{btw} maps to cross-event relational/intermediate interpolation.

\cref{tab:supp_visplay_diagnosis} reports the round-by-round task generation and solver feedback statistics of VisPlay~\cite{he2025visplay} across Rounds 1--5 plotted in \cref{fig:intro} (task-by-task 11-family training proportions for VisPlay are included in \cref{tab:supp_train_dist}).

\begin{table*}[t]
    \centering
    \caption{
    \textbf{Round-wise empirical diagnosis of unconstrained Questioner--Solver co-evolution (VisPlay~\cite{he2025visplay}) across Rounds 1--5 on \texttt{Qwen3-VL-8B-Instruct}.}
    Unconstrained task generation collapses onto single-event perception while Solver self-consistency rises and Questioner--Solver label agreement degrades across rounds.
    }
    \label{tab:supp_visplay_diagnosis}
    \small
    \setlength{\tabcolsep}{5.0pt}
    \renewcommand{\arraystretch}{1.12}
    \resizebox{\textwidth}{!}{%
    \begin{tabular}{llccccccc}
        \toprule
        \rowcolor{tabhead}
        \textbf{Category} & \textbf{Diagnostic Metric} & \textbf{R1} & \textbf{R2} & \textbf{R3} & \textbf{R4} & \textbf{R5} & \textbf{Total / Avg.} & \textbf{Trend (R1$\rightarrow$R5)} \\
        \midrule
        & Valid Generated Pool ($N_{\mathrm{gen}}$) & 954 & 966 & 984 & 979 & 991 & 4,874 & $+37$ \\
        & Retained Training Tasks ($N_{\mathrm{train}}$) & 588 & 724 & 732 & 772 & 774 & 3,590 & $+186$ \\
        \rowcolor{warnrow}\cellcolor{white}
        & Tier-1 Single-Hop Share (\texttt{det}/\texttt{cnt}/\texttt{rel}) & 99.66\% & 99.72\% & 100.00\% & 99.87\% & 99.87\% & 99.83\% & $+0.21\%$ \\
        & Tier-2 Two-Hop Share (\texttt{chg}/\texttt{nxt}/\texttt{fst}/\texttt{post}) & 0.34\% & 0.28\% & 0.00\% & 0.13\% & 0.13\% & 0.17\% & $-0.21\%$ \\
        \rowcolor{warnrow}\cellcolor{white}\multirow{-5}{*}{\textbf{Task Generation}}
        & Tier-3 Multi-Hop Chain Share (\texttt{ord}/\texttt{btw}) & 0.00\% & 0.00\% & 0.00\% & 0.00\% & 0.00\% & 0.00\% & $0.00\%$ \\
        \midrule
        & Solver Mean Self-Consistency ($s$) & 0.460 & 0.489 & 0.490 & 0.527 & 0.521 & 0.497 & \textcolor{teal!80!black}{$+0.061$} \\
        \rowcolor{tier1bg}\cellcolor{white}
        & High-Consistency Task Share ($s \ge 0.3$) & 77.3\% & 88.5\% & 88.0\% & 93.9\% & 92.0\% & 87.9\% & \textcolor{teal!80!black}{$+14.7\%$} \\
        \rowcolor{warnrow}\cellcolor{white}\multirow{-3}{*}{\textbf{Solver Feedback}}
        & Questioner--Solver Pseudo-Label Agreement & 17.3\% & 11.8\% & 14.7\% & 12.7\% & 8.1\% & 12.9\% & \textcolor{gray}{$-9.2\%$} \\
        \midrule
        \rowcolor{tier1bg}\cellcolor{white}
        & Full 5-Benchmark Average (\%) & 52.38\% & 52.30\% & 52.48\% & 52.50\% & 52.44\% & 52.42\% & \textcolor{teal!80!black}{$+0.06\text{pp}$} \\
        \rowcolor{warnrow}\cellcolor{white}\multirow{-2}{*}{\textbf{Downstream Eval}}
        & Video-Oasis 4-Benchmark Average (\%) & 25.72\% & 25.32\% & 25.64\% & 25.30\% & 25.47\% & 25.49\% & \textcolor{gray}{$-0.25\text{pp}$} \\
        \bottomrule
    \end{tabular}%
    }
\end{table*}

\section{Implementation, Training, and Evaluation Hyperparameters}
\label{sec:supp_hyperparams}

\paragraph{Harness References on the Shared Open-o3 Pool.}
Video-RSI~\cite{luo2026videorsi} and VHRSI~\cite{xu2026videoharness} are each trained for five rounds on the same $600$ Open-o3-Video clips used for \texttt{Qwen3-VL-8B-Instruct}. Both call \texttt{deepseek-v4-pro} as the external model, while the visual executor remains the frozen \texttt{Qwen3-VL-8B-Instruct}. Their frame budgets follow the published settings and are not matched to the $32$-frame protocol.

\paragraph{Diagnostic Set ($\mathcal{D}_{\mathrm{val}}$) and Round Budget ($M$).}
For \texttt{Qwen3.5-9B/27B}, the frozen diagnostic set $\mathcal{D}_{\mathrm{val}}$ is compiled from a held-out pool of $400$ LLaVA-Video-178K and CG-Bench clips strictly disjoint from the $600$ training clips, yielding $901$ blind-probed items across $240$ videos for \texttt{Qwen3.5-9B} and $895$ items across $245$ videos for \texttt{Qwen3.5-27B} (up to $100$ per motif family). For \texttt{Qwen3-VL-8B-Instruct}, it is compiled from a held-out pool of $200$ Open-o3-Video clips strictly disjoint from the $600$ training clips, yielding $224$ blind-probed items across $133$ videos (up to $27$ per abundant family, with scarce families retained in full).
For deficit routing $w_f^{(t)} = \max(0.05,\, 1 - c_f^{(t-1)})$, families with at least $10$ diagnostic probes use empirical deficit weighting directly, whereas scarce families with fewer than $10$ probes on $\mathcal{D}_{\mathrm{val}}$ (\texttt{fst} and \texttt{chg}, where small-sample accuracy has high variance) are left unthrottled during subgraph extraction and have all of their blind-probed candidates retained in full before the remaining budget $M$ is allocated by $w_f^{(t)}$.
During training task acquisition, we enforce a per-video extraction cap per motif family that is scaled by the family's target quota $Q_f^{(t)}$ and bounded above by $4$ items, using round-robin selection across videos so no single clip dominates, yielding per-round training set sizes $M \in [1{,}168,\, 1{,}312]$ on \texttt{Qwen3-VL-8B-Instruct} and $M \in [1{,}761,\, 2{,}097]$ on \texttt{Qwen3.5-9B/27B}.

\paragraph{Label Check of the Guiding Signal.}
Because $\mathcal{D}_{\mathrm{val}}$ is compiled automatically by the initial policy $\pi_{\theta}^{(0)}$ without human annotations, individual probes may still exhibit minor phrasing noise or shot-scoped ambiguity; however, deficit routing relies only on family-level aggregate accuracy $c_f^{(t-1)}$ rather than instance-level perfection, provided systematic mislabeling does not dominate. To assess the reliability of this self-generated signal \emph{post hoc} (strictly for diagnostic verification, leaving $\mathcal{D}_{\mathrm{val}}$ untouched in all experiments), we audited all three diagnostic sets using \texttt{Grok 4.7} at $1\,\text{fps}$ (at most $128$ frames per video, switching to adaptive uniform $128$-frame sampling across the full duration for clips exceeding $128\,\text{s}$). On the $224$ Open-o3-Video probes for \texttt{Qwen3-VL-8B-Instruct} ($133$ clips), the auditor judges the recorded reference option to be visually supported on $223/224$ items ($99.55\%$) and aligned with the intended motif topology on all $224$ items; the single flagged factual error is a \texttt{fst} probe in which a man in a blue shirt is already visible at $6\,\text{s}$ before the recorded woman in a tank top appears at $41\,\text{s}$. Under the same $1\,\text{fps}$ (at most $128$-frame) review on the \texttt{Qwen3.5} diagnostic sets, the recorded reference option is visually supported on $859/901$ items ($95.34\%$) and aligned with the claimed motif family on $886/901$ items ($98.34\%$) for \texttt{Qwen3.5-9B}, and supported on $872/895$ items ($97.43\%$) and motif-aligned on $890/895$ items ($99.44\%$) for \texttt{Qwen3.5-27B}. While automated MLLM auditing is an approximate proxy rather than exhaustive human verification, it suggests that ST-KG compilation keeps label noise low enough to provide a stable family-level routing signal.

\paragraph{GRPO Training Infrastructure and Hyperparameters.}
All reinforcement learning experiments are implemented on top of the \texttt{VERL} framework using PyTorch FSDP2 (with parameter and optimizer offloading) for the actor and reference models and \texttt{vLLM} ($\text{TP}=2$) for rollout generation across $8$ GPUs.
During GRPO training, each video is uniformly sampled at $32$ frames with the vision tower frozen and SDPA attention enabled.
We use a global training batch size of $8$, a PPO mini-batch size of $8$, and $G=8$ rollouts per prompt ($64$ rollouts per gradient step). The maximum prompt length is set to $65,536$ tokens ($32,768$ for \texttt{Qwen3-VL-8B-Instruct}) and the maximum response length is $4,096$ tokens, with dynamic batching capped at $24,576$ tokens per GPU.
We optimize the actor using AdamW with a learning rate of $1 \times 10^{-6}$, vanilla policy loss with token-mean loss aggregation, a symmetric clipping ratio of $0.2$, a KL penalty coefficient of $0.02$ against the reference policy $\pi_{\theta}^{(t-1)}$, and an entropy coefficient of $0.0$ for up to $1$ epoch per round.
The reward is the binary format-verified rule of \cref{sec:method_grpo}: a rollout scores $1$ only when an \texttt{Analyze:} section appears before an \texttt{Answer:} line and the letter on that \texttt{Answer:} line matches the reference option; missing either part, the two parts in the wrong order, or a wrong letter all score $0$, with no fallback to a bare letter elsewhere in the output.

\paragraph{Evaluation Benchmarks and Decoding Parameters.}
We evaluate on five long-video benchmarks across both full distributions (F) and Video-Oasis~\cite{videooasis} shortcut-filtered subsets (O):
(1) \textbf{VideoMME-Long}~\cite{fu2025videomme} ($900$ full / $263$ Oasis items),
(2) \textbf{Video-Holmes}~\cite{videoholmes} ($1,837$ full / $958$ Oasis items across $270$ films),
(3) \textbf{LongVideoBench}~\cite{wu2024longvideobench} ($1,337$ validation full / $543$ Oasis items),
(4) \textbf{LVBench}~\cite{lvbench} ($1,549$ full / $740$ Oasis items), and
(5) \textbf{MLVU}~\cite{zhou2024mlvu} ($2,174$ full items; Video-Oasis does not provide an MLVU subset).
In all evaluations, videos are sampled at $2\,\text{fps}$ and uniformly subsampled to $32$ frames across the full video duration when exceeding $32$ frames, and all accuracies are computed over the strict full-set and Video-Oasis denominators above (scoring any unextracted or errored response as incorrect).
For \texttt{Qwen3-VL-8B-Instruct} (\cref{tab:qwen3vl_full_oasis,tab:ablation}), the 32-frame base, Video-Zero, and \our\ are evaluated using the official recommended inference sampling parameters ($\text{temperature}=0.7$, $\text{top-}p=0.8$, $\text{top-}k=20$, $\text{presence\_penalty}=1.5$) averaged over $3$ random seeds ($\text{seed} \in \{1111, 2222, 3333\}$), whereas VisPlay and the component ablation variants (\cref{tab:ablation}) use deterministic greedy decoding ($\text{temperature}=0.0$).
For \texttt{Qwen3.5-9B} and \texttt{Qwen3.5-27B} (\cref{tab:main_qwen35}), base models are evaluated under official sampling ($\text{temperature}=1.0$, $\text{top-}p=0.95$, $\text{top-}k=20$, $\text{presence\_penalty}=1.5$, as greedy decoding on the off-the-shelf base models suffers from severe repetition loops that fail to terminate), and self-evolved checkpoints are evaluated deterministically using greedy decoding ($\text{temperature}=0.0$, $\text{presence\_penalty}=2.0$, with a repetition-suppression fallback pass only for runaway traces that fail option extraction).

\section{Detailed Mechanism and Ablation Analyses}
\label{sec:supp_ablations}

\paragraph{Comprehensive 11-Family Curriculum Evolution Across Baselines and Ablations.}
\cref{tab:supp_train_dist} compares the 11-family and 3-tier task distributions across downstream evaluation benchmarks, unconstrained self-play (VisPlay across R1--R5), ablation variants (w/o All, w/o KG, and w/o Diag.\ across R1--R5), and \our\ (across R1--R5) on \texttt{Qwen3-VL-8B-Instruct}.
While downstream benchmarks require substantial multi-hop composition ($44.8\%$ on Full and $59.3\%$ on Video-Oasis across Tiers 2--3), VisPlay's unconstrained generation concentrates almost entirely on single-frame Tier-1 perception ($99.7\%$--$100.0\%$, with $0.0\%$ Tier-3 tasks across all five rounds).
Similarly, removing self-diagnosis (w/o Diag.) leaves Tier-1 perception over-represented ($65.2\%$--$68.3\%$ across R1--R5) and Tier-3 chains under-sampled ($13.9\%$--$16.7\%$).
Without ST-KG grounding (w/o KG, $N=1{,}312$ in R1), full question-by-question semantic auditing (\texttt{R1 Audited} row in \cref{tab:supp_train_dist}) shows both cross-tier and intra-tier degradation:
(1) from Tier 3 to Tier 1, $95/123$ nominal Tier-3 items---specifically $89/93$ nominal \texttt{btw} items and $6/30$ nominal \texttt{ord} items---degenerate into single-frame spatial or attribute queries (\texttt{det}), leaving $24$ true \texttt{ord} ($1.83\%$) and $4$ true \texttt{btw} ($0.30\%$), or $28/1{,}312 = 2.13\%$ audited Tier-3 (vs.\ $9.38\%$ nominal);
(2) from Tier 2 to Tier 1, $160/614$ nominal Tier-2 items degenerate into single-frame \texttt{det} ($94/207$ \texttt{nxt}, $55/153$ \texttt{chg}, $10/143$ \texttt{fst}, and $1/111$ \texttt{post}, while another $109/111$ \texttt{post} items degenerate into two-hop \texttt{nxt}, leaving $454/1{,}312 = 34.60\%$ audited Tier-2 vs.\ $46.80\%$ nominal); and
(3) combining the $575$ nominal Tier-1 items with the $95$ Tier-3 and $160$ Tier-2 items above raises audited Tier-1 share from $43.83\%$ ($575/1{,}312$) to $63.26\%$ ($830/1{,}312$); within Tier 1 itself, all $143/143$ nominal \texttt{rel} items and $16/19$ nominal \texttt{with} items also collapse into \texttt{det} ($493/1{,}312 = 37.58\%$), and $68/72$ nominal \texttt{wcnt} items violate $|\Delta| \ge 3$ and collapse into \texttt{cnt} ($330/1{,}312 = 25.15\%$).
Across R1--R5, w/o KG's nominal Tier-3 share further declines from $9.38\%$ (R1) to $7.62\%$ (R4) and $6.48\%$ (R5).
In contrast, \our\ maintains coverage across all 11 motif families and shifts quota from Tier-1 skills as their $\mathcal{D}_{\mathrm{val}}$ accuracy rises (\texttt{cnt}: $17.53\% \rightarrow 11.73\%$; \texttt{with}: $16.08\% \rightarrow 13.78\%$) toward multi-hop temporal structures (\texttt{ord}: $+2.00\text{pp}$, \texttt{nxt}: $+1.91\text{pp}$, \texttt{fst}: $+1.09\text{pp}$, and Multi-Hop T2+T3 share: $+4.70\text{pp}$ from R1 to R5; supply-bounded Tier-2 families such as \texttt{chg} and \texttt{post} stay at $1.28\%$--$1.98\%$ and $2.14\%$--$2.90\%$, as strict cross-event entity verification and blind probing leave $15$--$26$ and $25$--$38$ valid candidates per round, all of which are retained).

\begin{table*}[t]
    \centering
    \caption{
    \textbf{Comprehensive 11-family and 3-tier training task distributions (\%) on \texttt{Qwen3-VL-8B-Instruct}} comparing downstream benchmark demands (over the $6{,}338$ Full and $2{,}042$ Video-Oasis items mapped to the 11-skill taxonomy), unconstrained self-evolution (VisPlay R1--R5), ablation variants (w/o All, w/o KG, and w/o Diag.\ R1--R5), and \textbf{\our\ (Full R1--R5)}. Tier summary columns are computed from exact item counts before rounding.
    }
    \label{tab:supp_train_dist}
    \setlength{\tabcolsep}{3.2pt}
    \renewcommand{\arraystretch}{1.05}
    \resizebox{\textwidth}{!}{%
    \begin{tabular}{ll*{5}{c}|*{4}{c}|*{2}{c}|ccc|c}
        \toprule
        \rowcolor{tabhead}
        &
        & \multicolumn{5}{c|}{\textbf{Tier 1: 1-Hop Intra-Event}}
        & \multicolumn{4}{c|}{\textbf{Tier 2: 2-Hop Cross-Event}}
        & \multicolumn{2}{c|}{\textbf{Tier 3: $\ge$3-Hop}}
        & \multicolumn{3}{c|}{\textbf{Hop-Tier Summary}}
        & \textbf{Multi-Hop} \\
        \cmidrule(lr){3-7} \cmidrule(lr){8-11} \cmidrule(lr){12-13} \cmidrule(lr){14-16}
        \rowcolor{tabhead}
        \multirow{-2}{*}{\textbf{Method / Split}} & \multirow{-2}{*}{\textbf{Round}}
          & \texttt{det} & \texttt{with} & \texttt{rel} & \texttt{cnt} & \texttt{wcnt}
          & \texttt{fst} & \texttt{nxt} & \texttt{chg} & \texttt{post}
          & \texttt{ord} & \texttt{btw}
          & \textbf{Tier 1} & \textbf{Tier 2} & \textbf{Tier 3} & \textbf{(T2+T3)} \\
        \midrule
        \rowcolor{tabsec}
        \multicolumn{17}{l}{\textit{Downstream Evaluation Benchmark Task Distribution (Target Capability Demand)}} \\
        \midrule
        \rowcolor{tier1bg}
        Full 5-Benchmark Demand & -- & 49.87 & 1.15 & 0.17 & 0.76 & 3.25 & 1.04 & 8.91 & 17.10 & 1.48 & 11.74 & 4.51 & 55.21 & 28.54 & 16.25 & 44.79 \\
        \rowcolor{tier2bg}
        Video-Oasis Subset Demand & -- & 37.61 & 1.91 & 0.10 & 1.08 & 0.00 & 1.52 & 9.70 & 26.15 & 1.62 & 15.33 & 5.00 & 40.70 & 38.98 & 20.32 & 59.30 \\
        \midrule
        \rowcolor{tabsec}
        \multicolumn{17}{l}{\textit{Unconstrained Questioner--Solver Self-Evolution Baseline}} \\
        \midrule
        \multirow{5}{*}{VisPlay~\cite{he2025visplay}}
        & R1 & 84.86 & 0.00 & 6.46 & 8.33 & 0.00 & 0.00 & 0.00 & 0.34 & 0.00 & 0.00 & 0.00 & 99.66 & 0.34 & 0.00 & 0.34 \\
        & R2 & 89.78 & 0.00 & 5.80 & 4.14 & 0.00 & 0.00 & 0.00 & 0.28 & 0.00 & 0.00 & 0.00 & 99.72 & 0.28 & 0.00 & 0.28 \\
        & R3 & 86.89 & 0.00 & 7.79 & 5.33 & 0.00 & 0.00 & 0.00 & 0.00 & 0.00 & 0.00 & 0.00 & 100.00 & 0.00 & 0.00 & 0.00 \\
        & R4 & 87.82 & 0.00 & 4.66 & 7.38 & 0.00 & 0.00 & 0.00 & 0.13 & 0.00 & 0.00 & 0.00 & 99.87 & 0.13 & 0.00 & 0.13 \\
        & R5 & 92.25 & 0.00 & 4.01 & 3.62 & 0.00 & 0.00 & 0.00 & 0.13 & 0.00 & 0.00 & 0.00 & 99.87 & 0.13 & 0.00 & 0.13 \\
        \midrule
        \rowcolor{tabsec}
        \multicolumn{17}{l}{\textit{Component Ablation Variants on \texttt{Qwen3-VL-8B-Instruct} (Rounds 1--5)}} \\
        \midrule
        \multirow{5}{*}{w/o All (No KG, No Diag.)}
        & R1 & 7.72 & 1.16 & 11.62 & 11.22 & 3.15 & 11.58 & 9.58 & 11.24 & 11.71 & 10.32 & 10.70 & 34.87 & 44.11 & 21.02 & 65.13 \\
        & R2 & 7.65 & 1.17 & 11.72 & 11.30 & 2.48 & 11.90 & 9.02 & 11.48 & 11.88 & 10.76 & 10.65 & 34.32 & 44.27 & 21.41 & 65.68 \\
        & R3 & 8.57 & 0.76 & 11.85 & 11.17 & 2.70 & 11.85 & 8.57 & 11.51 & 11.93 & 10.69 & 10.43 & 35.04 & 43.85 & 21.11 & 64.96 \\
        & R4 & 9.18 & 0.97 & 11.74 & 10.98 & 3.00 & 11.78 & 8.27 & 11.41 & 11.82 & 10.53 & 10.33 & 35.87 & 43.26 & 20.86 & 64.13 \\
        & R5 & 9.68 & 0.90 & 11.63 & 10.84 & 2.87 & 11.76 & 8.14 & 11.45 & 11.67 & 10.64 & 10.41 & 35.92 & 43.03 & 21.05 & 64.08 \\
        \midrule
        \multirow{6}{*}{w/o KG (No ST-KG)}
        & R1 & 6.02 & 1.45 & 10.90 & 19.97 & 5.49 & 10.90 & 15.78 & 11.66 & 8.46 & 2.29 & 7.09 & 43.83 & 46.80 & 9.38 & 56.17 \\
        & \textit{R1 (Audited)} & \textit{37.58} & \textit{0.23} & \textit{0.00} & \textit{25.15} & \textit{0.30} & \textit{10.14} & \textit{16.92} & \textit{7.47} & \textit{0.08} & \textit{1.83} & \textit{0.30} & \textit{63.26} & \textit{34.60} & \textit{2.13} & \textit{36.74} \\
        & R2 & 5.03 & 1.68 & 12.58 & 18.90 & 5.03 & 10.06 & 16.84 & 11.74 & 8.84 & 3.51 & 5.79 & 43.22 & 47.48 & 9.30 & 56.78 \\
        & R3 & 5.41 & 1.75 & 13.64 & 16.39 & 3.58 & 13.64 & 16.77 & 12.50 & 6.78 & 4.12 & 5.41 & 40.78 & 49.70 & 9.53 & 59.22 \\
        & R4 & 8.77 & 0.99 & 12.12 & 15.40 & 4.50 & 13.19 & 13.19 & 15.40 & 8.84 & 2.90 & 4.73 & 41.77 & 50.61 & 7.62 & 58.23 \\
        & R5 & 7.16 & 1.68 & 13.11 & 14.33 & 4.65 & 14.33 & 13.19 & 14.33 & 10.75 & 2.74 & 3.73 & 40.93 & 52.59 & 6.48 & 59.07 \\
        \midrule
        \multirow{5}{*}{w/o Diag. (No Self-Diag.)}
        & R1 & 18.72 & 13.92 & 9.53 & 13.07 & 13.07 & 3.36 & 7.75 & 2.98 & 3.75 & 7.89 & 5.96 & 68.31 & 17.84 & 13.85 & 31.69 \\
        & R2 & 17.57 & 13.02 & 8.65 & 13.06 & 13.06 & 3.39 & 8.57 & 3.18 & 4.13 & 8.79 & 6.60 & 65.35 & 19.27 & 15.38 & 34.65 \\
        & R3 & 17.10 & 12.19 & 8.57 & 13.89 & 13.89 & 3.88 & 8.16 & 2.29 & 3.36 & 9.60 & 7.06 & 65.64 & 17.69 & 16.66 & 34.36 \\
        & R4 & 17.36 & 12.40 & 7.70 & 14.13 & 14.13 & 3.72 & 8.57 & 2.86 & 3.34 & 9.02 & 6.76 & 65.73 & 18.49 & 15.78 & 34.27 \\
        & R5 & 16.99 & 12.74 & 8.73 & 13.35 & 13.35 & 3.77 & 8.36 & 2.68 & 3.91 & 9.11 & 7.00 & 65.17 & 18.72 & 16.11 & 34.83 \\
        \midrule
        \rowcolor{tabsec}
        \multicolumn{17}{l}{\textit{\textbf{\our\ (Full)}: ST-KG Grounding + Two-Level Self-Diagnosis Across All 5 Iterative Rounds}} \\
        \midrule
        \rowcolor{oursrow}
        & R1 & 8.99 & 16.08 & 6.86 & 17.53 & 12.35 & 4.65 & 8.54 & 1.98 & 2.90 & 10.67 & 9.45 & 61.81 & 18.06 & 20.12 & 38.19 \\
        \rowcolor{oursrow}
        & R2 & 9.38 & 16.84 & 8.38 & 12.42 & 11.81 & 5.11 & 8.92 & 1.83 & 2.44 & 12.96 & 9.91 & 58.84 & 18.29 & 22.87 & 41.16 \\
        \rowcolor{oursrow}
        & R3 & 8.65 & 14.21 & 8.99 & 13.61 & 11.64 & \textbf{5.74} & 9.76 & 1.28 & 2.14 & \textbf{13.96} & 10.02 & \textbf{57.11} & 18.92 & \textbf{23.97} & \textbf{42.89} \\
        \rowcolor{oursrow}
        & R4 & 10.70 & 13.78 & 10.36 & 12.50 & 11.99 & 4.97 & 8.99 & 1.54 & 2.23 & 11.22 & \textbf{11.73} & 59.33 & 17.72 & 22.95 & 40.67 \\
        \rowcolor{oursrow}
        & R5 & 11.73 & 13.78 & 8.13 & 11.73 & 11.73 & \textbf{5.74} & \textbf{10.45} & 1.37 & 2.83 & 12.67 & 9.85 & \textbf{57.11} & \textbf{20.38} & 22.52 & \textbf{42.89} \\
        \cmidrule(lr){2-17}
        \rowcolor{ourspeak}\cellcolor{oursrow}\multirow{-6}{*}{\textbf{\our\ (Ours)}}
        & $\Delta$ (R5$-$R1) & \textcolor{teal!80!black}{$+2.74$} & \textcolor{gray}{$-2.30$} & \textcolor{teal!80!black}{$+1.27$} & \textcolor{gray}{$-5.80$} & \textcolor{gray}{$-0.62$} & \textcolor{teal!80!black}{$+1.09$} & \textcolor{teal!80!black}{$+1.91$} & \textcolor{gray}{$-0.61$} & \textcolor{gray}{$-0.07$} & \textcolor{teal!80!black}{$+2.00$} & \textcolor{teal!80!black}{$+0.40$} & \textcolor{gray}{$-4.70$} & \textcolor{teal!80!black}{$+2.32$} & \textcolor{teal!80!black}{$+2.40$} & \textcolor{teal!80!black}{$+4.70$} \\
        \bottomrule
    \end{tabular}%
    }
\end{table*}

\paragraph{Family-Wise Diagnostic Trajectory on $\mathcal{D}_{\mathrm{val}}$.}
\cref{tab:supp_dval_vl8b} reports the per motif family diagnostic accuracy across all five rounds (Base and R1--R5) on $\mathcal{D}_{\mathrm{val}}$ on \texttt{Qwen3-VL-8B-Instruct} corresponding to \cref{fig:ablation_mechanism}(c) (w/o KG is evaluated on its own self-generated probe set, so absolute scores are not directly comparable across the two probe sets). In \our\ (Full), overall $\mathcal{D}_{\mathrm{val}}$ accuracy rises from $39.73\%$ (Base) to $51.79\%$ (R2), consolidates at $49.55\%$--$47.77\%$ (R3--R4), and reaches $54.46\%$ ($+14.73\text{pp}$ over Base) at R5. In w/o KG, the disguised probe set starts at $57.09\%$ (Base), drops to $55.94\%$ at R3, and ends at $60.15\%$ ($+3.06\text{pp}$ over Base) at R5.

\begin{table*}[t]
    \centering
    \caption{
    \textbf{Family-wise diagnostic accuracy (\%) across R1--R5 on $\mathcal{D}_{\mathrm{val}}$ on \texttt{Qwen3-VL-8B-Instruct}}
    (probe counts in Full: $n=27$ per motif family except \texttt{ord} ($18$), \texttt{post} ($10$), \texttt{fst} ($4$), and \texttt{chg} ($3$); w/o KG is evaluated on its own self-generated disguised probe set, so absolute values are not directly comparable across the two probe sets).
    }
    \label{tab:supp_dval_vl8b}
    \setlength{\tabcolsep}{3.1pt}
    \renewcommand{\arraystretch}{1.06}
    \resizebox{\textwidth}{!}{%
    \begin{tabular}{lccccccc|ccccccc}
        \toprule
        \rowcolor{tabhead}
        & \multicolumn{7}{c|}{\textbf{\our\ (Full)}}
        & \multicolumn{7}{c}{\textbf{w/o KG}} \\
        \cmidrule(lr){2-8} \cmidrule(lr){9-15}
        \rowcolor{tabhead}
        \multirow{-2}{*}{\textbf{Motif Family ($f$)}}
        & \textbf{Base} & \textbf{R1} & \textbf{R2} & \textbf{R3} & \textbf{R4} & \textbf{R5} & \textbf{$\Delta$ (R5$-$Base / Peak)}
        & \textbf{Base} & \textbf{R1} & \textbf{R2} & \textbf{R3} & \textbf{R4} & \textbf{R5} & \textbf{$\Delta$ (R5$-$Base / Peak)} \\
        \midrule
        \rowcolor{tier1bg}
        \texttt{det}  & 62.96 & 55.56 & 55.56 & 55.56 & 59.26 & \textbf{70.37} & \textbf{+7.41} / \textbf{+7.41} & 81.48 & 85.19 & 85.19 & 77.78 & 70.37 & 77.78 & $-3.70$ / $+3.71$ \\
        \rowcolor{tier1bg}
        \texttt{with} & 18.52 & 33.33 & 48.15 & \textbf{59.26} & 51.85 & 55.56 & \textbf{+37.04} / \textbf{+40.74} & 85.71 & 85.71 & 85.71 & 85.71 & 85.71 & 85.71 & $0.00$ / $0.00$ \\
        \rowcolor{tier1bg}
        \texttt{rel}  & 40.74 & 40.74 & 44.44 & \textbf{51.85} & 48.15 & 48.15 & $+7.41$ / \textbf{+11.11} & 66.67 & 62.96 & 62.96 & 59.26 & 59.26 & 59.26 & $-7.41$ / $-3.71$ \\
        \rowcolor{tier1bg}
        \texttt{cnt}  & 48.15 & \textbf{74.07} & \textbf{74.07} & 62.96 & 59.26 & \textbf{74.07} & \textbf{+25.92} / \textbf{+25.92} & 33.33 & 44.44 & 55.56 & 33.33 & 48.15 & 55.56 & $+22.23$ / $+22.23$ \\
        \rowcolor{tier1bg}
        \texttt{wcnt} & 37.04 & 55.56 & 51.85 & 48.15 & 59.26 & \textbf{70.37} & \textbf{+33.33} / \textbf{+33.33} & 37.04 & 48.15 & 40.74 & 40.74 & 55.56 & 51.85 & $+14.81$ / $+18.52$ \\
        \midrule
        \rowcolor{tier2bg}
        \texttt{fst}  & 25.00 & \textbf{50.00} & \textbf{50.00} & 25.00 & 25.00 & 25.00 & $0.00$ / \textbf{+25.00} & 66.67 & 70.37 & 62.96 & 62.96 & 55.56 & 55.56 & $-11.11$ / $+3.70$ \\
        \rowcolor{tier2bg}
        \texttt{nxt}  & 40.74 & 48.15 & \textbf{51.85} & 40.74 & 33.33 & 40.74 & $0.00$ / \textbf{+11.11} & 51.85 & 48.15 & 48.15 & 59.26 & 55.56 & 59.26 & $+7.41$ / $+7.41$ \\
        \rowcolor{tier2bg}
        \texttt{chg}  & 100.00 & 66.67 & 100.00 & 100.00 & 33.33 & 66.67 & $-33.33$ / $0.00$ & 48.15 & 59.26 & 59.26 & 51.85 & 48.15 & 55.56 & $+7.41$ / $+11.11$ \\
        \rowcolor{tier2bg}
        \texttt{post} & 40.00 & 30.00 & 30.00 & 30.00 & 30.00 & \textbf{40.00} & $0.00$ / $0.00$ & 74.07 & 74.07 & 81.48 & 74.07 & 70.37 & 66.67 & $-7.40$ / $+7.41$ \\
        \midrule
        \rowcolor{tier3bg}
        \texttt{ord}  & 55.56 & 55.56 & 61.11 & \textbf{66.67} & 50.00 & 61.11 & $+5.55$ / \textbf{+11.11} & 45.45 & 36.36 & 45.45 & 45.45 & 45.45 & 45.45 & $0.00$ / $0.00$ \\
        \rowcolor{tier3bg}
        \texttt{btw}  & 14.81 & 14.81 & \textbf{33.33} & 22.22 & \textbf{33.33} & 25.93 & \textbf{+11.12} / \textbf{+18.52} & 51.85 & 55.56 & 59.26 & 40.74 & 55.56 & 59.26 & $+7.41$ / $+7.41$ \\
        \midrule
        \rowcolor{ourspeak}
        \textbf{Overall $\mathcal{D}_{\mathrm{val}}$} & 39.73 & 46.43 & 51.79 & 49.55 & 47.77 & \textbf{54.46} & \textbf{+14.73} / \textbf{+14.73} & 57.09 & 60.54 & 61.69 & 55.94 & 57.85 & 60.15 & $+3.06$ / $+4.60$ \\
        \bottomrule
    \end{tabular}%
    }
\end{table*}

\paragraph{Five-Round Blind-Probe Supply and Full-vs.-Oasis Ranking Inversion.}
Across all five rounds (R1--R5) on \texttt{Qwen3-VL-8B-Instruct}, comparing the pre-probe candidate pools against the blind-probe-verified pools explains both the overall filtering rate and the Tier-3 supply gap:
(1) \textbf{Overall blind-probe survival:} ST-KG compilation passes $49.84\%$ ($1{,}422/2{,}853$), $51.45\%$ ($1{,}458/2{,}834$), $47.03\%$ ($1{,}273/2{,}707$), $48.52\%$ ($1{,}291/2{,}661$), and $44.78\%$ ($1{,}318/2{,}943$) of all candidates in R1--R5 (i.e., $48.6\%$--$55.2\%$ rejected as text-solvable shortcuts), whereas free-form generation passes only $33.95\%$ ($1{,}733/5{,}105$), $33.98\%$ ($1{,}711/5{,}035$), $35.28\%$ ($1{,}766/5{,}006$), $34.16\%$ ($1{,}752/5{,}129$), and $34.84\%$ ($1{,}771/5{,}083$) across R1--R5 ($64.7\%$--$66.1\%$ rejected).
(2) \textbf{Tier-3 multi-hop survival:} On Tier-3 chains (\texttt{ord} + \texttt{btw}), ST-KG compilation passes $66.84\%$ ($264/395$), $68.81\%$ ($300/436$), $62.08\%$ ($280/451$), $67.14\%$ ($282/420$), and $55.49\%$ ($263/474$) across R1--R5, compared to $11.46\%$ ($123/1{,}073$), $11.32\%$ ($122/1{,}078$), $11.83\%$ ($125/1{,}057$), $9.35\%$ ($100/1{,}070$), and $7.94\%$ ($85/1{,}070$) for free-form generation ($5.8\times$, $6.1\times$, $5.2\times$, $7.2\times$, and $7.0\times$ higher with ST-KG; on \texttt{ord} alone, free-form generation rejects $94.3\%$, $91.5\%$, $89.9\%$, $93.0\%$, and $93.3\%$ of candidates in R1--R5).
Finally, comparing full-benchmark (F) and Video-Oasis (O) performance across R1--R5 shows a \emph{ranking inversion} without ST-KG grounding: on unfiltered full benchmarks, w/o KG and w/o All reach $53.22\%$ / $53.17\%$ and $52.99\%$ / $52.80\%$ in R4/R5, whereas on the shortcut-filtered Video-Oasis subsets they trail \our\ by $-0.86\text{pp}$ / $-1.19\text{pp}$ (w/o KG) and $-2.13\text{pp}$ / $-2.03\text{pp}$ (w/o All) at R4/R5.

\end{document}